\documentclass[draftcls,onecolumn]{IEEEtran}
\usepackage[T1]{fontenc}
\usepackage[hyphens]{url}  
\usepackage{graphicx} 
\usepackage{algorithm}
\usepackage{algpseudocode}
\usepackage{newfloat}
\usepackage{listings}
\floatstyle{ruled}
\newfloat{listing}{tb}{lst}{}
\floatname{listing}{Listing}
\usepackage{multirow}
\usepackage{pifont}        
\usepackage{amsmath}
\usepackage{amssymb}
\usepackage{bm}
\usepackage{booktabs}
\usepackage[hidelinks]{hyperref}

\newcommand{\x}{\mathbf{x}}
\newcommand{\y}{\mathbf{y}}
\newcommand{\A}{\mathbf{A}}
\newcommand{\I}{\mathbf{I}}
\newcommand{\bepsilon}{\bm{\epsilon}}
\newcommand{\ms}[2]{\ensuremath{\mbox{#1}_{\mbox{\scriptsize$\pm$#2}}}}
\newcommand{\bms}[2]{\ensuremath{\mbox{\textbf{#1}}_{\mbox{\scriptsize$\pm$#2}}}}

\title{Learning Instance-Specific Timestep Schedules for Few-Step Diffusion Inverse Problems}
\author{
    Yujia Wu$^{\rm 1}$,
    Lingdan Wu$^{\rm 1}$,
    Sicheng Zhao$^{\rm 2}$,
    Zhaoqiang Liu$^{\rm 1\ \ast}$
    \thanks{$^{\rm 1}$University of Electronic Science and Technology of China.} 
    
    \thanks{$^{\rm 2}$Guangdong University of Technology.} 
    
    \thanks{$^{\ast}$Corresponding author.} 
}

\begin{document}

\maketitle

\begin{abstract}
While diffusion priors have achieved strong performance in imaging inverse problems, timestep scheduling becomes increasingly consequential under a limited reverse step budget. Existing diffusion inverse solvers generally use a schedule shared across images, either predefined or optimized for a specific setting. To assess whether such a shared schedule is sufficient, we optimize the schedule separately for each instance using ground truth reconstruction quality and find that suitable schedules differ across images and initial noise realizations. However, we find that direct regression from reconstruction features produces nearly identical schedules across images, suggesting that the available features and reconstruction objective provide insufficient pressure for instance-dependent scheduling. Motivated by these findings, we introduce LIST, an instance-specific timestep scheduler for existing diffusion inverse solvers. At the first reverse step, LIST employs the initial reconstruction estimate and its measurement-corrected counterpart to predict the complete schedule. Rather than predicting raw timestep values directly, LIST represents the schedule as a mixture of fixed valid templates. This structured parameterization allows the predictor to model how the limited sampling budget is allocated over the entire trajectory. A diversity regularizer on the mixture weights further discourages collapse to a shared schedule. Without modifying the underlying solver or adding diffusion NFEs, LIST can be shared across multiple degradation operators. Experimental results suggest that instance-specific timestep allocation improves reconstruction quality over shared schedules in few-step diffusion inverse problems.
\end{abstract}

\section{Introduction}

Linear imaging inverse problems aim to recover a clean image from a degraded measurement $\y\in\mathbb{R}^{m}$, modeled as
\begin{equation}
    \label{eq:measurement}
    \y = \A\x^* + \sigma_{\text{y}}\bepsilon_{\text{y}},
    \qquad
    \bepsilon_{\text{y}} \sim \mathcal{N}(\bm 0,\I_m),
\end{equation}
where $\x^*\in\mathbb{R}^{d}$ is the unknown clean image, $\A\in\mathbb{R}^{m\times d}$ is a known forward operator, and $\sigma_{\text{y}}\geq 0$ is the noise level.
Pretrained diffusion models (DMs)~\cite{ho2020denoising,songscore} are widely employed as generative priors for this recovery task. When combined with measurement guidance or data-consistency updates at inference time, they can be applied in a plug-and-play manner across forward operators~\cite{kawar2022ddrm,wang2023ddnm,chung2023diffusion,song2023pigdm,zhu2023denoising}.
Sampling from a DM requires many neural function evaluations (NFEs), and diffusion inverse solvers further interleave a measurement correction at each step~\cite{zhang2025lle}.
We focus on the behavior of diffusion inverse solvers under few NFEs.

Most work accelerates DM sampling alone in several ways, including distilling the denoising trajectory~\cite{salimans2022progressive,song2023consistency}, constructing higher-order numerical solvers~\cite{lu2022dpmsolver,zhao2023unipc}, and optimizing solver parameters or nonuniform timestep discretizations~\cite{xue2024optimizing,sabour2024ays,tong2025LD3,sun2026just}.
For inverse problems, acceleration should additionally account for repeated measurement corrections along the trajectory, and existing methods reduce the cost of data-consistency updates~\cite{chungdecomposed,kim2026fastdips}, develop efficient solvers for quantized measurements~\cite{tang2025learning,chen2025diffusion,ma2026recovery}, adapt the spatial resolution of the prior~\cite{zheng2026dynamic}, or optimize sampling and correction parameters~\cite{alcalar2024zaps,wu2026tracing,zhang2025lle}.
Across these approaches, the sampling schedule and any tuned solver parameters are fixed for a given setting and shared across all inputs, rather than adapted to individual samples.
For image generation, in contrast, some methods adapt the timestep schedule to each input, for example predicting it from the initial noise and generation conditions~\cite{INDIS}.
For inverse problems, we investigate whether the schedule should likewise be adapted to each input.

\begin{figure}[t]
    \centering
    \includegraphics[width=0.32\linewidth]{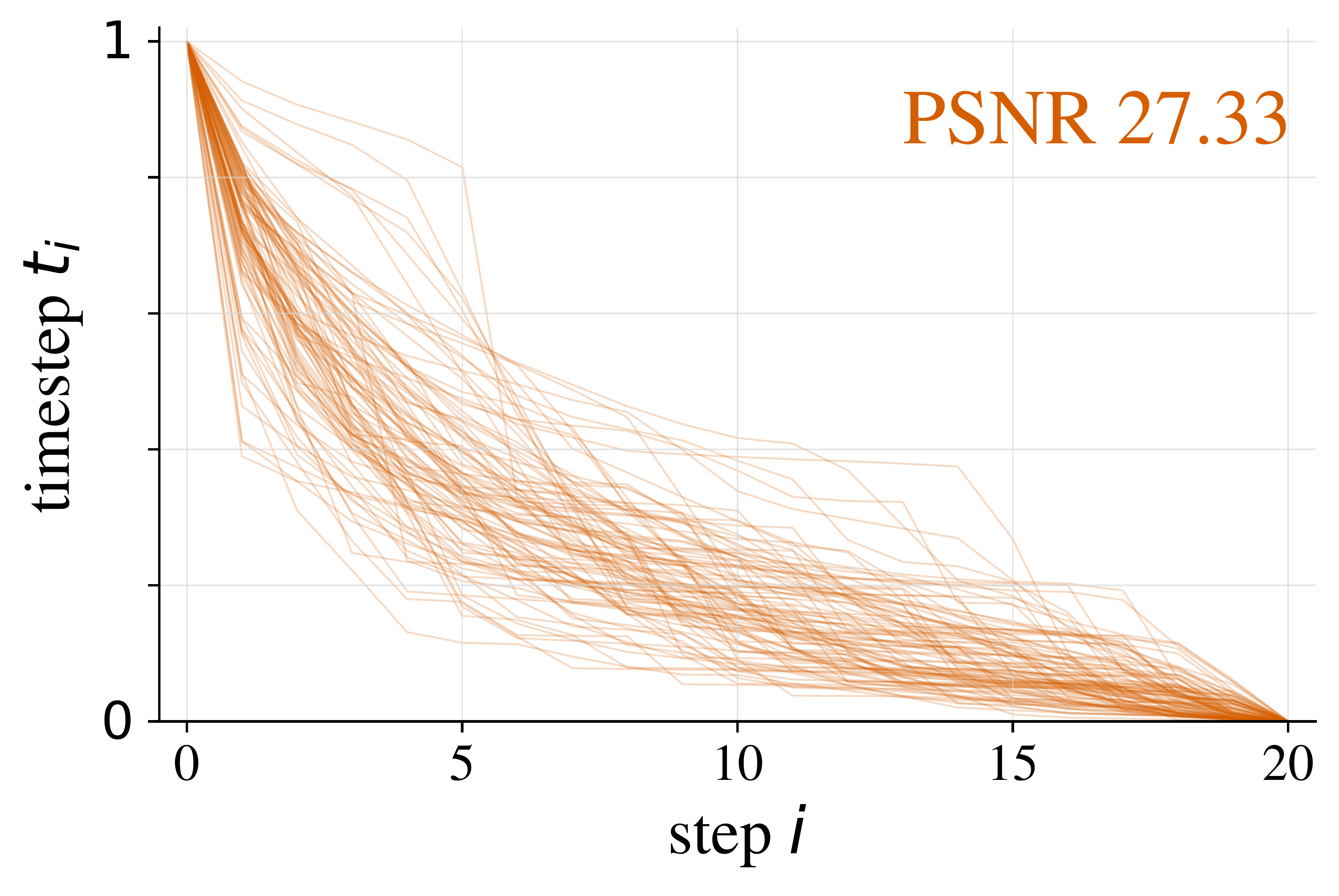}\hfill
    \includegraphics[width=0.32\linewidth]{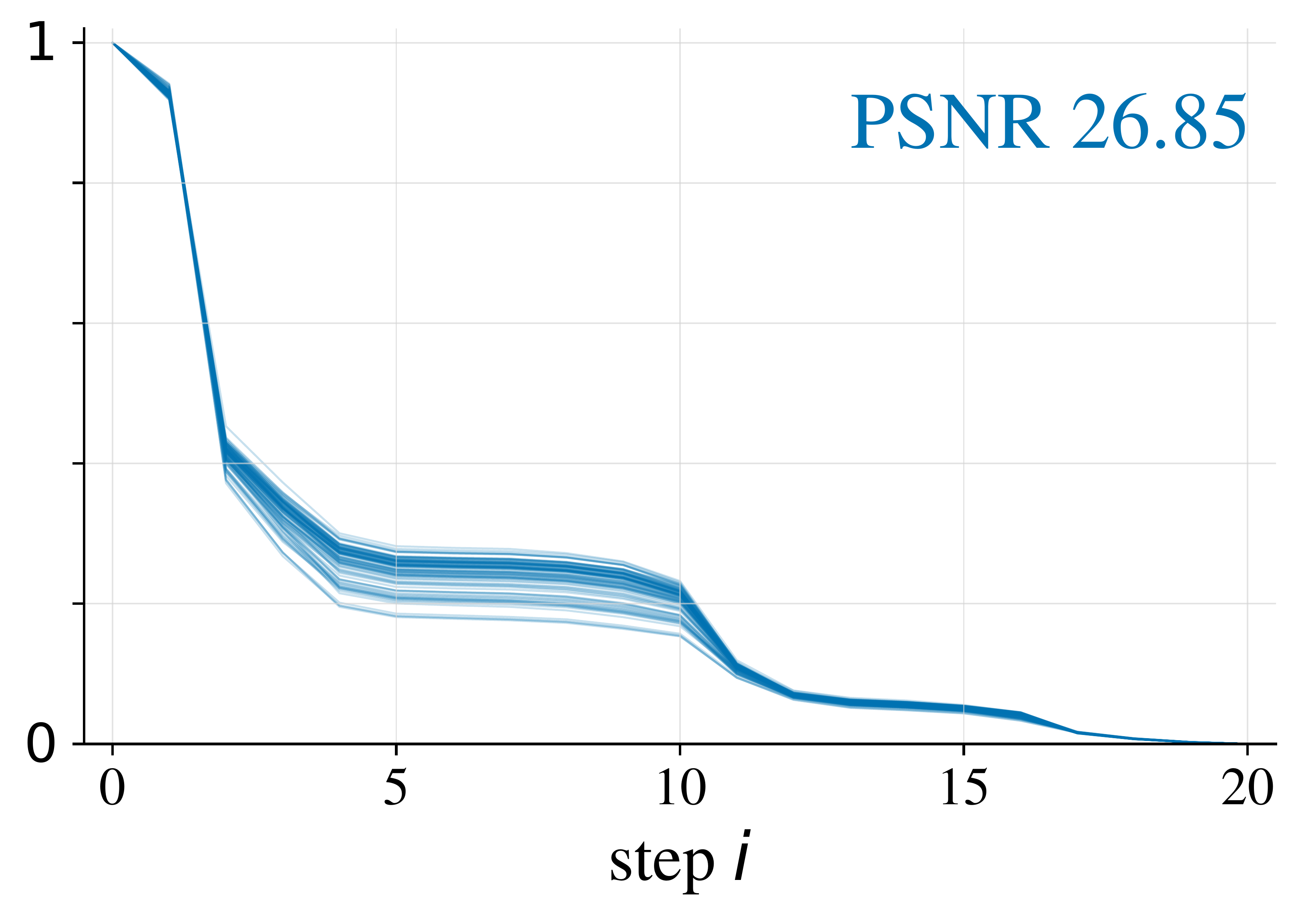}\hfill
    \includegraphics[width=0.32\linewidth]{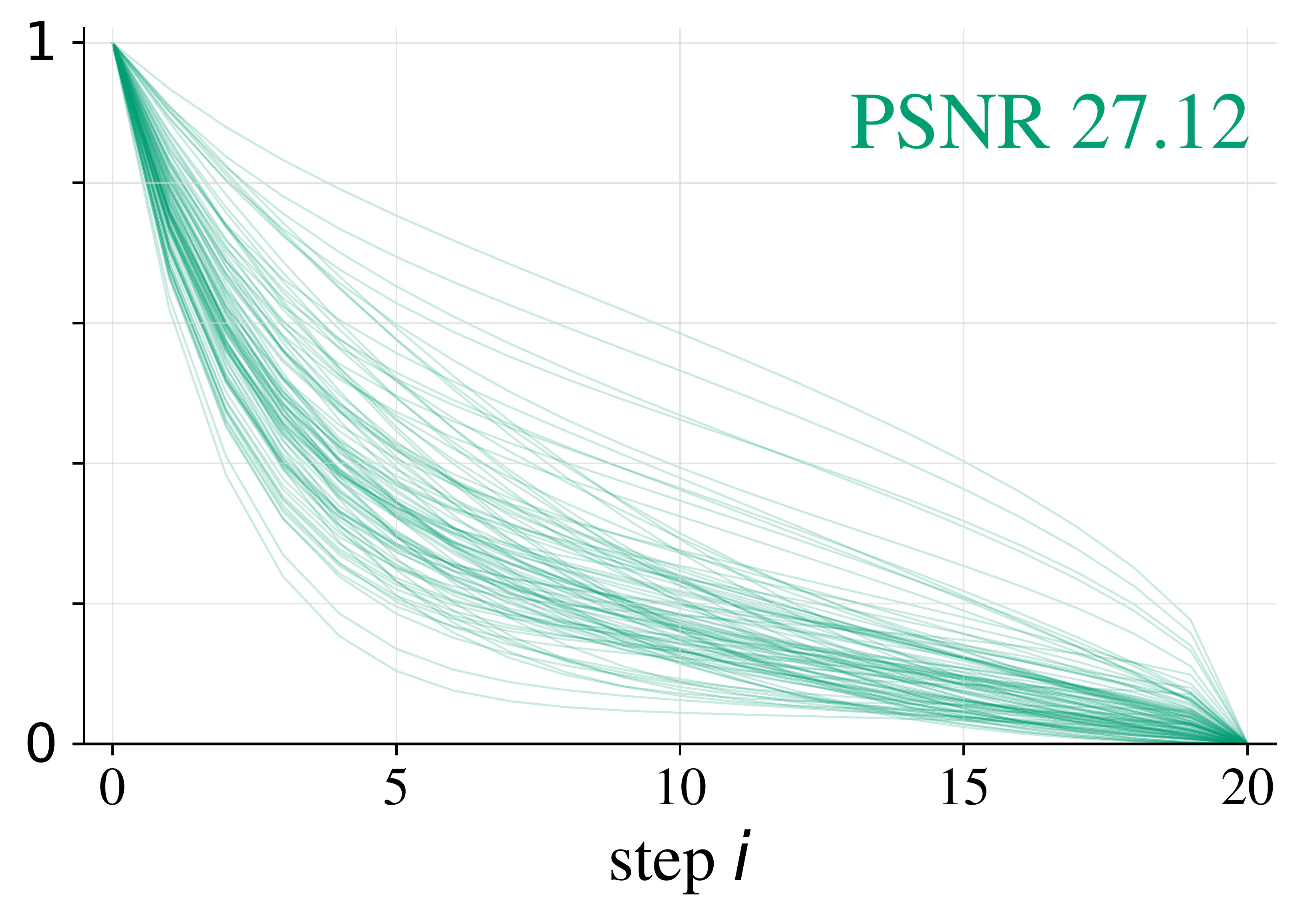}

    \parbox[t]{0.32\linewidth}{\centering\small \textbf{(a)} Oracle}\hfill
    \parbox[t]{0.32\linewidth}{\centering\small \textbf{(b)} Direct prediction}\hfill
    \parbox[t]{0.32\linewidth}{\centering\small \textbf{(c)} LIST}
    \includegraphics[width=0.95\linewidth]{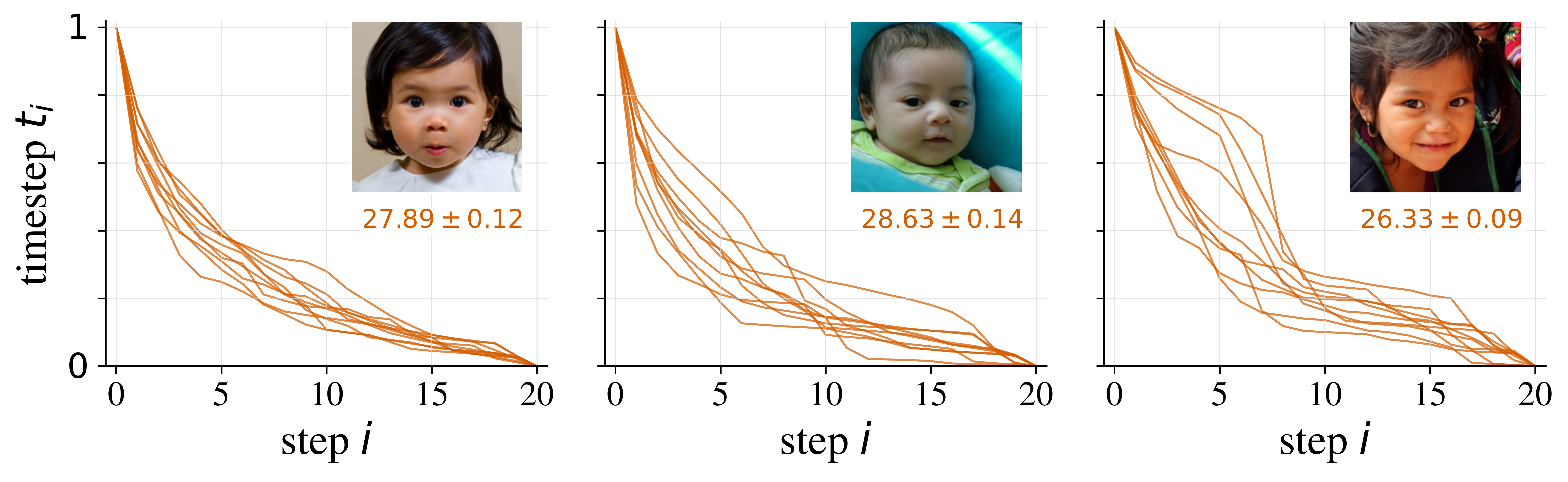}

    \parbox[t]{0.95\linewidth}{\centering\small \textbf{(d)} Oracle, varying initial noise}
    \caption{
        Timestep schedules under a fixed reconstruction setting. Panels (a)--(c) vary only the image, and panel (d) varies the initial noise for fixed images using ten realizations each.
    }
    \label{fig:schedule-comparison}
\end{figure}

To examine this question, we employ an offline oracle that optimizes the schedule separately for each inverse instance, defined by a measurement, its forward operator, and the initial noise, against a reconstruction objective that requires the ground truth image.
Under a fixed reconstruction setting, the optimized schedules differ across images, as shown in Figure~\ref{fig:schedule-comparison}(a), and for a fixed image they also vary across independently drawn initial noise, as shown in Figure~\ref{fig:schedule-comparison}(d).
An effective schedule therefore varies across instances within a single reconstruction setting.
Following INDIS~\cite{INDIS}, a direct approach is to regress the full schedule from the information available at the first reverse step, namely an initial estimate of the clean image and its measurement-corrected counterpart.
In practice, this predictor returns nearly the same schedule for different instances, as shown in Figure~\ref{fig:schedule-comparison}(b). Furthermore, exchanging predicted schedules across samples changes reconstruction quality only slightly, thus the residual differences amount to perturbations rather than instance-specific adaptation.
Unlike a text prompt, which carries explicit semantic cues about the desired content and complexity, a degraded measurement specifies the target only implicitly, and under the reconstruction objective alone a single schedule that performs adequately across instances already attains a low training loss.
We regard two schedules as different when they allocate the sampling budget differently along the trajectory, whereas the collapsed predictions differ only by small displacements of individual timesteps that leave this allocation unchanged.

We therefore propose Learning Instance-Specific Timesteps (LIST), which predicts a schedule as a mixture of fixed valid templates from the initial and corrected estimates rather than predicting the timesteps directly.
The templates range from schedules that keep most steps at high noise levels to schedules that concentrate them near the end of the trajectory, hence the predicted mixture weights specify how an instance allocates its sampling budget. In addition, any mixture is again a valid schedule, and separating the predictions in this space separates them at the level of the allocation, as shown in Figure~\ref{fig:schedule-comparison}(c).
Both predictor inputs lie in image space and the correction step already incorporates the measurement and forward operator, thus a single predictor can be shared across forward operators for a given solver and sampling budget, and it is evaluated once at the first reverse step without extra diffusion NFE.

Our contributions are summarized as follows:
\begin{itemize}
    \item We present an empirical study of instance-level timestep allocation in diffusion inverse problems, showing that oracle schedules vary with the image and the initial noise, whereas direct regression collapses to a schedule that is effectively independent of the instance.

    \item We propose LIST, an instance-specific scheduler for existing diffusion inverse solvers that represents each schedule as a mixture of fixed valid templates, thereby encoding instance-level differences in sampling-budget allocation without additional diffusion NFEs.

    \item Across multiple datasets, inverse solvers, forward operators, and sampling budgets, LIST improves reconstruction fidelity and perceptual quality over baselines that share one schedule across instances.
\end{itemize}

\section{Related Work}
\subsection{Diffusion-Based Imaging Inverse Problems}

Many zero-shot methods combine a pretrained diffusion prior with measurement-dependent guidance or data-consistency updates at inference, avoiding retraining for each forward operator.
For linear inverse problems, DDRM~\cite{kawar2022ddrm} derives an SVD-based restoration process, while DDNM~\cite{wang2023ddnm} enforces range-space consistency and uses DM to recover the null-space component.
MCG~\cite{chung2022mcg} constrains the reverse process using the data manifold, DPS~\cite{chung2023diffusion} approximates likelihood guidance for general noisy and nonlinear operators, $\Pi$GDM~\cite{song2023pigdm} incorporates pseudoinverse guidance, and DiffPIR~\cite{zhu2023denoising} combines diffusion denoising with plug-and-play proximal correction.

Subsequent work improves posterior approximation through variational inference~\cite{mardani2023variational}, sequential Monte Carlo~\cite{dou2024diffusion}, intermediate posterior sequences~\cite{janati2024divide}, mixture approximations with Gibbs sampling~\cite{janati2025mixture}, covariance optimization~\cite{peng2024improving}, and midpoint guidance~\cite{moufad2024variational}.
Complementary optimization-based approaches treat diffusion models as plug-in priors~\cite{wang2024dmplug} or refine denoised and intermediate representations under measurement constraints~\cite{zhang2024unleashing,zheng2025integrating}.
DAPS~\cite{zhang2025improving} introduces decoupled noise annealing and DAPS++~\cite{chen2025daps++} separates diffusion-based initialization from likelihood optimization.
Extensions include latent-space~\cite{rout2023psld,song2023resample,rout2024beyond,raphaeli2025silo}, blind reconstruction~\cite{chung2023parallel,murata2023gibbsddrm,laroche2024fast,zheng2026blind}, and robustness to corrupted measurements~\cite{zheng2026outlier}.

\subsection{Diffusion Sampling Acceleration}

One line of work trains models that generate samples in only a few transitions using distillation techniques~\cite{salimans2022progressive, song2023consistency,fu2025learnable}. Another line keeps the pretrained diffusion model fixed and reduces the required number of model evaluations: DDIM~\cite{song2021ddim} enables step skipping through a deterministic process, while DPM-Solver~\cite{lu2022dpmsolver}, DEIS~\cite{zhang2022DEISiPNDM}, and UniPC~\cite{zhao2023unipc} construct higher-order solvers for the diffusion ODE.

More directly related to our setting, AMED~\cite{zhou2024amed} and S4S~\cite{frankel2025s4s} learn solver coefficients from diffusion trajectories or teacher outputs, Watson \textit{et al.}~\cite{watson2022learning} learn the discretization through a sample-quality objective, DMN~\cite{xue2024optimizing} and AYS~\cite{sabour2024ays} optimize nonuniform timesteps, GITS~\cite{chen2024gits} selects timesteps according to trajectory geometry, LD3~\cite{tong2025LD3} matches a stronger teacher sampler, and B\'ezierFlow~\cite{min2026bezierflow} learns a structured scheduler for few-step generation.
These methods learn one solver or schedule shared across samples. 
Related rescheduling has also been studied for diffusion inversion~\cite{sun2026timestep}, rather than for inverse problem solving.
Adaptivity within a single trajectory has instead been obtained by predicting the next noise level at each step with a reinforcement-learned module~\cite{ye2025schedule}, which makes a decision at every step rather than fixing one schedule in advance.

Acceleration has also been studied for diffusion inverse problems. SubDAPS~\cite{zheng2026dynamic} reduces spatial computation, DDS~\cite{chungdecomposed} and FAST-DIPS~\cite{kim2026fastdips} reduce the cost of measurement correction, and SSD~\cite{liu2024ssd} shortens the trajectory by starting from a measurement-derived transitional state.
SITCOM~\cite{alkhouri2025sitcom} enforces step-wise consistency conditions that reduce the number of sampling steps, and few-step restoration has also been obtained by guiding a distilled consistency prior with data-fidelity terms~\cite{garber2025cm4ir}.
ZAPS~\cite{alcalar2024zaps} adapts timestep-dependent likelihood weights at test time, while timestep schedules and solver parameters have also been optimized for specific reconstruction pipelines~\cite{wu2026tracing,zhang2025lle}. Unlike these methods, LIST keeps the solver fixed and predicts a complete schedule for each inverse instance.

INDIS~\cite{INDIS} extends timestep optimization to instance-aware discretization for diffusion and flow-based generation, predicting a complete discretization and solver-related parameters from the initial noise and optional generation conditions before sampling, and is perhaps the closest prior work to LIST.
For text-to-image generation, INDIS uses a text prompt and the initial noise as its conditions, which states the intended content and complexity explicitly, whereas an inverse instance is described by a degraded measurement, a forward operator, and an initial noisy state.
Our motivating analysis shows that directly regressing a complete schedule from the estimates produces nearly shared predictions, whereas LIST represents each schedule as a mixture of fixed valid templates to capture differences in sampling-budget allocation along the trajectory.

\section{Preliminaries}

\subsection{Diffusion Models}

Let $\x_0\in\mathbb{R}^{d}$ denote a clean image drawn from the data distribution $p_{\mathrm{data}}$.
Diffusion models define noisy variables $\{\x_t\}_{t\in[0,1]}$ that gradually transform data into Gaussian noise~\cite{ho2020denoising,songscore}, where time is normalized such that the terminal time is one.
We consider the Gaussian perturbation kernel
\begin{equation}
    \label{eq:forward-marginal}
    q(\x_t\mid\x_0)
    =
    \mathcal{N}\!\left(
        \alpha_t\x_0,
        \sigma_t^2\I_d
    \right),
\end{equation}
where the scalar functions $\alpha_t$ and $\sigma_t$ determine the signal and noise levels at time $t$, with $\alpha_0=1$, $\sigma_0=0$, $\alpha_1\approx 0$, and $\sigma_1\approx 1$. Consequently, $\x_1$ approximately follows a standard Gaussian distribution.

A pretrained noise predictor $\bepsilon_{\theta}(\x_t,t)$ estimates the Gaussian noise component in $\x_t$.
Tweedie's formula gives the following estimate of the clean image~\cite{efron2011tweedie}
\begin{equation}
    \label{eq:tweedie}
    \x_{0\mid t}
    =
    \mathcal{D}_{\theta}(\x_t,t)
    =
    \frac{
        \x_t
        -
        \sigma_t\bepsilon_{\theta}(\x_t,t)
    }{
        \alpha_t
    },
\end{equation}
where $\mathcal{D}_{\theta}$ denotes the denoiser and $\x_{0\mid t}$ denotes the clean image estimate inferred from $\x_t$ at time $t$.

The reverse trajectory uses a timestep schedule $\mathbf{t}=(t_0,\ldots,t_N)^{\top}$ drawn from the set of valid schedules
\begin{equation}
    \label{eq:timestep-schedule}
    \Omega_N
    =
    \left\{
        \mathbf{t}
        \,\middle|\,
        t_0=1,
        \;
        t_N=0,
        \;
        t_{i-1}>t_{i},
        \;
        i=1,\ldots,N
    \right\}.
\end{equation}
Here, $N$ denotes the number of reverse steps, and a schedule contains $N+1$ timestep points.
With only a few steps, sample quality becomes more sensitive to where these points are placed~\cite{karras2022elucidating}.

\subsection{Diffusion Inverse Problems}

We address the linear inverse problem formulated by Eq.~\eqref{eq:measurement}, recovering $\x^*$ from $\y$ and $\A$ using a pretrained diffusion prior.
Existing diffusion inverse solvers combine the prior with measurement information through different correction rules~\cite{kawar2022ddrm,chung2023diffusion,wang2023ddnm,zhu2023denoising,zhang2025improving}.
Since our method modifies only the timestep schedule, it does not require a common analytical formulation of these rules, and following LLE~\cite{zhang2025lle} we write the considered solvers as repeated denoising, correction, and transition operations.
The solver starts from $\x_{t_0}\sim\mathcal{N}(\bm 0,\I_d)$ with $t_0=1$.
At timestep $t_i$, the denoising operation produces a clean image estimate
\begin{equation}
    \label{eq:denoiser}
    \x_{0\mid t_i}
    =
    \mathcal{D}_{\theta}(\x_{t_i},t_i),
\end{equation}
the correction operation uses the measurement and forward operator
\begin{equation}
    \label{eq:corrector}
    \hat{\x}_{0\mid t_i}
    =
    \mathcal{C}
    \left(
        \x_{0\mid t_i},
        \A,
        \y
    \right),
\end{equation}
and the transition operation maps the corrected estimate to the next noisy state
\begin{equation}
    \label{eq:noiser}
    \x_{t_{i+1}}
    =
    \psi
    \left(
        \hat{\x}_{0\mid t_i},
        t_{i+1}
    \right),
\end{equation}
where $\mathcal{C}$ and $\psi$ denote the corrector and the transition operator specified by the inverse solver, and $\hat{\x}_{0\mid t_i}$ denotes the corrected image estimate.
Depending on the solver, $\psi$ may additionally depend on the current noisy state, the predicted noise, internal randomness, and solver parameters, and these optional arguments are omitted for notational simplicity.
The solver repeats the three operations for $i=0,\ldots,N-1$ and returns $\x_{t_N}$ as the final reconstruction.

\section{Motivation}
\label{sec:motivating-analysis}

Let $\x_{t_N}(\mathbf{t})$ denote the reconstruction returned by the inverse solver under a schedule $\mathbf{t}\in\Omega_N$.
Following LLE~\cite{zhang2025lle}, we measure its quality by
\begin{equation}
    \label{eq:reconstruction-loss}
    \mathcal{L}_{\mathrm{rec}}(\mathbf{t})
    =
    \left\|
        \x_{t_N}(\mathbf{t})-\x^*
    \right\|_2
    +
    \omega\mathrm{LPIPS}
    \left(
        \x_{t_N}(\mathbf{t}),
        \x^*
    \right),
\end{equation}
where $\x^*$ is the ground-truth image, $\mathrm{LPIPS}$ denotes the learned perceptual image patch similarity~\cite{zhang2018lpips}, and $\omega\geq 0$ balances the pixel-wise and perceptual terms.
Then the oracle schedule of an instance is specified as follows:
\begin{equation}
    \label{eq:oracle-schedule}
    \mathbf{t}^{*}
    =
    \arg\operatorname*{min}_{\mathbf{t}\in\Omega_N}
    \mathcal{L}_{\mathrm{rec}}(\mathbf{t}).
\end{equation}
We approximate $\mathbf{t}^{*}$ by treating the timesteps as continuous variables and backpropagating $\mathcal{L}_{\mathrm{rec}}$ through the unrolled reconstruction process for 1000 gradient steps, using DiffPIR with 20 reverse steps for $4\times$ super-resolution on FFHQ~\cite{karras2019ffhq}. We use this setting for the main analysis and provide results under additional reconstruction settings in the appendix.

Holding the inverse solver and the initial noisy state fixed, we solve Eq.~\eqref{eq:oracle-schedule} separately for different images, and the resulting schedules differ, as shown in Figure~\ref{fig:schedule-comparison}(a).
Holding instead a single image fixed and drawing ten independent initial noisy states, we obtain the schedules in Figure~\ref{fig:schedule-comparison}(d), which also differ within each group.
These results suggest that, in the studied setting, an effective schedule can depend on the image and the initial-noise realization, rather than only on the reconstruction setting. Additional analyses under other reconstruction settings in the appendix generally support this observation.

Following INDIS~\cite{INDIS}, which predicts an instance-aware schedule from the initial noise and a conditioning text prompt, we examine an analogous direct-regression approach for inverse problems as follows:
\begin{equation}
    \label{eq:direct-timestep-predictor}
    {\mathbf{t}}
    =
    \Gamma_{\xi}
    \left(
        \x_{0\mid t_0},
        \hat{\x}_{0\mid t_0}
    \right),
\end{equation}
where $\Gamma_{\xi}$ is a lightweight network with parameters $\xi$ that outputs the complete schedule ${\mathbf{t}}$ through its interval widths, such that every prediction lies in $\Omega_N$.
The estimate $\x_{0\mid t_0}$ depends on the initial noisy state, while $\hat{\x}_{0\mid t_0}$ additionally carries the measurement $\y$ and the forward operator $\A$ through the correction in Eq.~\eqref{eq:corrector}.
This baseline uses the same backbone and the same inputs as LIST and is trained by backpropagating $\mathcal{L}_{\mathrm{rec}}$ through the unrolled solver, with the architecture and further details given in the appendix.
As shown in Figure~\ref{fig:schedule-comparison}(b), the predicted schedules are nearly identical across images, and since exchanging them among samples leaves reconstruction quality nearly unchanged, as we quantify in the appendix, the residual differences act as perturbations rather than instance-specific adaptations.
A degraded measurement describes the target only implicitly, and under the reconstruction objective alone a single schedule that performs adequately on all instances already attains a low training loss, hence the predictor may converge to it.

To discourage this collapse in our setting, we introduce an explicit diversity term over the predicted template weights.
Two schedules differ in how they allocate the sampling budget along the trajectory, which is a property of the sequence rather than of any single timestep, whereas a distance between timestep vectors is separable across indices and is therefore increased just as much by uncoordinated displacements of individual timesteps as by a change of this allocation.
The next section parameterizes the schedule by mixture weights over fixed valid templates, which couples the coordinates and lets the diversity term act on the allocation, producing the instance-specific schedules in Figure~\ref{fig:schedule-comparison}(c).

\section{Method}
\label{sec:method}
\begin{figure*}[t]
    \centering
    \includegraphics[width=1.0\textwidth]{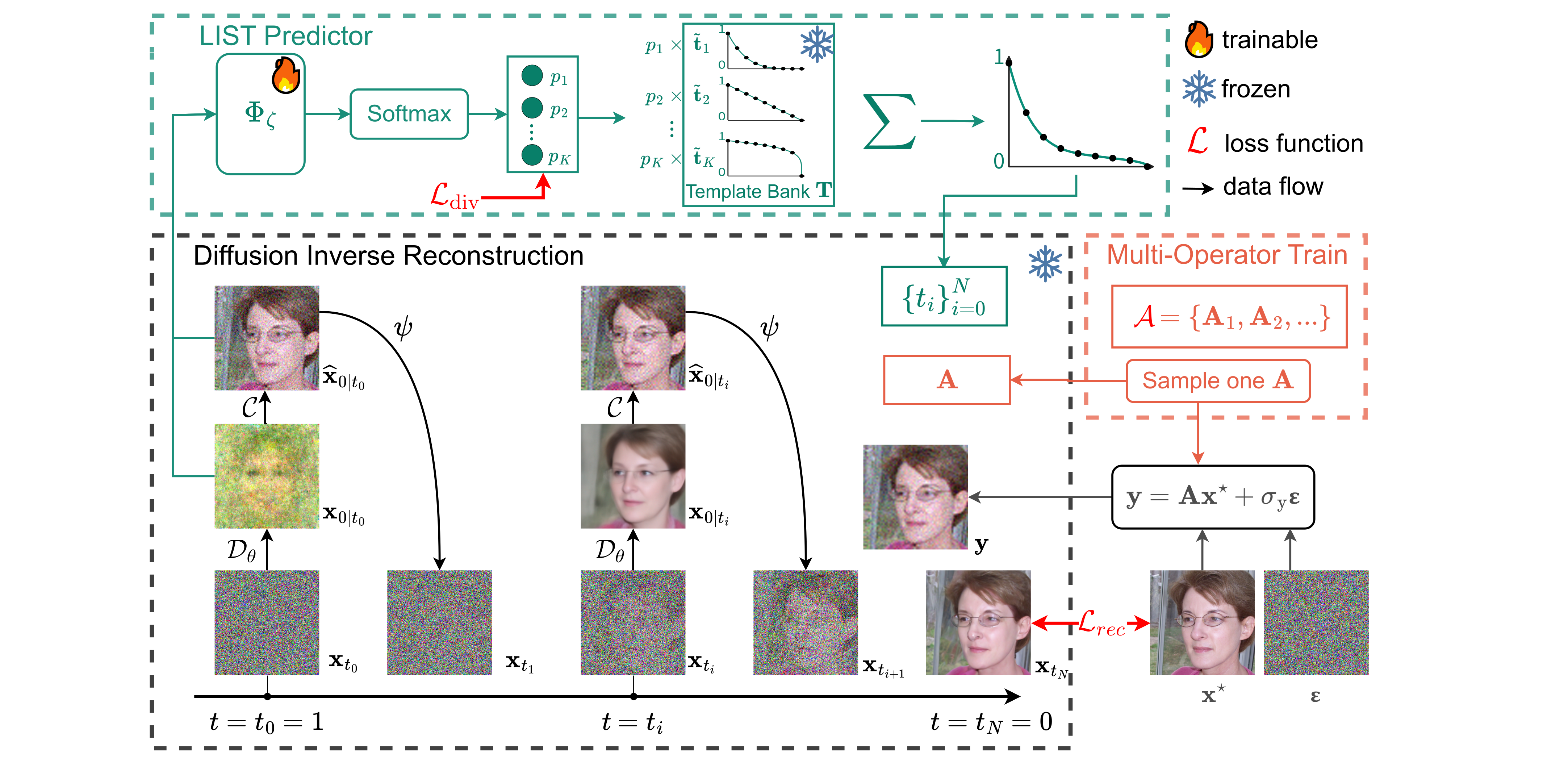}
    \caption{
        Overview of LIST.
        The first denoising and correction operations of the inverse solver produce the estimates $\x_{0\mid t_0}$ and $\hat{\x}_{0\mid t_0}$, from which the predictor $\Phi_{\zeta}$ outputs mixture weights $\mathbf{p}$ over a fixed bank of valid schedule templates $\mathbf{T}$.
        The mixture $\mathbf{t}=\mathbf{T}\mathbf{p}$ is the schedule used for the remaining reverse steps.
    }
    \label{fig:framework}
\end{figure*}

We propose LIST, which predicts a complete schedule $\mathbf{t}\in\Omega_N$ for each inverse instance from the initial Tweedie estimate $\x_{0\mid t_0}$ and the corrected estimate $\hat{\x}_{0\mid t_0}$.
Both estimates are already produced by the first denoising and correction operations of the solver without an additional diffusion NFE.
Figure~\ref{fig:framework} summarizes the procedure.

Rather than predicting the timesteps directly, LIST predicts how to mix a fixed template bank of $K\le N$ valid schedules, collected into the matrix
\begin{equation}
    \label{eq:template-bank}
    \mathbf{T}
    =
    \left[
        \widetilde{\mathbf{t}}^{(1)},\ldots,\widetilde{\mathbf{t}}^{(K)}
    \right]
    \in
    \mathbb{R}^{(N+1)\times K},
    \quad
    \widetilde{\mathbf{t}}^{(k)}\in\Omega_N.
\end{equation}
Each template $\widetilde{\mathbf{t}}^{(k)}$ follows a power-law family inspired by the $\rho$ parameterization of Karras \textit{et al.}~\cite{karras2022elucidating},
\begin{equation}
    \label{eq:schedule-template}
    \widetilde t^{(k)}_{i}
    =
    \left(
        1-\frac{i}{N}
    \right)^{\rho_k},
    \quad
    i=0,\ldots,N,
    \quad
    k=1,\ldots,K,
\end{equation}
where $\widetilde t^{(k)}_{i}$ is the $i$-th component of the $k$-th template. The distinct exponents $\rho_k>0$, with values both below and above one, produce schedules ranging from those that keep most steps at high noise levels to those that concentrate them near the end of the trajectory.
The predictor $\Phi_{\zeta}$ with parameters $\zeta$ maps the two estimates to mixture weights
\begin{equation}
    \label{eq:predict-mixture-weights}
    \mathbf{p}
    =
    \mathrm{softmax}
    \left(
        \Phi_{\zeta}
        \left(
            \x_{0\mid t_0},
            \hat{\x}_{0\mid t_0}
        \right)
    \right)
    \in
    \mathbb{R}^{K},
\end{equation}
and the schedule is the corresponding mixture of the templates in $\mathbf{T}$:
\begin{equation}
    \label{eq:get_schedule}
    \mathbf{t}
    =
    [t_0,\ldots,t_N]^{\top}
    =
    \mathbf{T}\mathbf{p}.
\end{equation}
Since the weights lie on the probability simplex, every predicted schedule is a convex combination of the corresponding templates, which preserves the endpoints and the strict ordering without optimizing constrained timestep coordinates directly.
A weight vector therefore determines how the sampling budget of an instance is allocated.
The architecture of $\Phi_{\zeta}$ is described in the appendix.

To discourage the collapse observed in the motivating analysis, let $\mathbf{p}^{(b)}$ be the weights predicted for the $b$-th sample of a minibatch of size $B$ and let $\bar{\mathbf{p}}=\frac{1}{B}\sum_{b=1}^{B}\mathbf{p}^{(b)}$.
We penalize
\begin{equation}
    \label{eq:diversity-regularization}
    \mathcal{L}_{\mathrm{div}}
    =
    -
    \log
    \left(
        \frac{1}{B}
        \sum_{b=1}^{B}
        \left\|
            \mathbf{p}^{(b)}
            -
            \bar{\mathbf{p}}
        \right\|_2^2
        +
        \delta
    \right),
\end{equation}
where $\delta>0$ is a small constant that keeps the logarithm finite, and the penalty is bounded below as the weights lie on the simplex.
Since $K\le N$ and the exponents are distinct, $\mathbf{T}$ has full column rank. Let $\mathbf{T}^{+}$ denote its Moore-Penrose pseudoinverse and let $\bar{\mathbf{t}}=\frac{1}{B}\sum_{b=1}^B\mathbf{t}^{(b)}$.
The penalized quantity then satisfies
\begin{equation}
    \label{eq:induced-metric}
    \|
        \mathbf{p}^{(b)}-\bar{\mathbf{p}}
    \|_2^2
    =
    (
        \mathbf{t}^{(b)}-\bar{\mathbf{t}}
    )^{\!\top}
    \mathbf{M}
    (
        \mathbf{t}^{(b)}-\bar{\mathbf{t}}
    ),
\end{equation}
where $\mathbf{M}=(\mathbf{T}^{+})^{\top}\mathbf{T}^{+}$ and $\mathbf{t}^{(b)}$ is the schedule predicted for the $b$-th sample, as derived in the appendix.
Eq.~\eqref{eq:diversity-regularization} is thus the negative logarithm of a variance of the predicted schedules measured under the metric $\mathbf{M}$ restricted to the column space of $\mathbf T$, which responds to a change of the allocation rather than individual timestep values.

Let $\mathcal{L}_{\mathrm{rec}}^{(b)}$ denote the objective of Eq.~\eqref{eq:reconstruction-loss} evaluated on the $b$-th sample with its predicted schedule.
The predictor is trained with
\begin{equation}
    \label{eq:training-objective}
    \mathcal{L}
    =
    \frac{1}{B}
    \sum_{b=1}^{B}
    \mathcal{L}_{\mathrm{rec}}^{(b)}
    +
    \lambda_{\mathrm{div}}
    \mathcal{L}_{\mathrm{div}},
\end{equation}
where the regularization strength $\lambda_{\mathrm{div}}>0$ is a hyperparameter.
While spreading the weights does not by itself make them informative, the reconstruction objective couples the predicted weights, and hence the schedule, to each individual instance.
Gradients reach $\zeta$ through the timesteps that enter the denoiser in Eq.~\eqref{eq:denoiser} and the transition operator in Eq.~\eqref{eq:noiser} along the unrolled trajectory, while the pretrained diffusion model and the solver remain fixed.
Algorithm~\ref{alg:training} summarizes the training process, and the detailed inference procedure is provided in the appendix.
At inference, LIST evaluates $\Phi_{\zeta}$ once after the first denoising and correction operations, and then runs the remaining solver steps using the predicted schedule, requiring only one evaluation of the lightweight predictor.

Each training sample draws a forward operator $\A_l$ from a predefined set $\mathcal{A}=\{\A_l\}_{l=1}^{|\mathcal{A}|}$.
Because the predictor operates on the image-space estimates $\x_{0\mid t_0}$ and $\hat{\x}_{0\mid t_0}$, with the latter incorporating the operator and measurement through the correction step, it can be trained jointly across all operators in $\mathcal{A}$.
For a fixed solver and sampling budget, LIST therefore requires only one training process for the predefined operator set and produces an instance-specific schedule for each reconstruction.
This differs from per-operator parameter optimization, which must be repeated for each forward operator. Once trained, LIST requires no additional training for any operator included in $\mathcal{A}$.

\begin{algorithm}[th]
    \caption{Training}
    \label{alg:training}
    \begin{algorithmic}[1]
        \Require Dataset $\mathcal{X}=\{\x^*_j\}_{j=1}^{|\mathcal{X}|}$, denoiser $\mathcal{D}_{\theta}$, corrector $\mathcal{C}$, transition operator $\psi$, sampling budget $N$, template bank $\mathbf{T}$, operator set $\mathcal{A}=\{\A_l\}_{l=1}^{|\mathcal{A}|}$, noise level $\sigma_{\text{y}}$, timestep predictor $\Phi_\zeta$ with initial parameters $\zeta$, learning rate $\eta$, loss parameters $\delta$, $\lambda_\mathrm{div}$, $\omega$
        \While {not converged}
                \State Sample $\x^*$ from $ \mathcal{X}$ and $\A$ from $\mathcal{A}$
                \State Sample $\bm{\epsilon}_y \sim \mathcal{N}(\bm 0, \I_m)$, $\y = \A\x^* + \sigma_{\text{y}}\bm{\epsilon}_y$
                \State $t_0 \gets 1$, sample $\x_{t_0} \sim \mathcal{N}(\bm 0, \I_d)$
                \For {$i \gets 0$ to $N-1$}
                    \State $\x_{0\mid t_{i}} \gets \mathcal{D}_\theta(\x_{t_i},t_i)$
                    \State $\hat{\x}_{0\mid t_{i}} \gets \mathcal{C}(\x_{0\mid t_i}, \A, \y)$
                    \If {$i=0$}
                        \State $\mathbf{p} \gets \mathrm{softmax}\!\left(\Phi_\zeta\!\left(\x_{0\mid t_0}, \hat{\x}_{0\mid t_0}\right)\right)$
                        \State $\mathbf{t} \gets \mathbf{T}\mathbf{p}$
                    \EndIf
                    \State $\x_{t_{i+1}} \gets \psi(\hat{\x}_{0\mid t_i},t_{i+1})$
                \EndFor
            \State $\zeta \gets \zeta-\eta\;\nabla_{\zeta}\mathcal{L}$ via Eq.~\eqref{eq:training-objective} with parameters $\delta$, $\lambda_\mathrm{div}$ and $\omega$
        \EndWhile
        \State \Return $\Phi_\zeta$
    \end{algorithmic}
\end{algorithm}

\section{Experiments}

\begin{table*}[t]
\centering
\caption{Quantitative comparison on FFHQ at 5 and 8 NFEs. The standard deviations are reported and best results are \textbf{bold}.}
\label{tab:ffhq-results}
\begingroup
\setlength{\tabcolsep}{5pt}
\renewcommand{\arraystretch}{1.08}
\small
\def\ms#1#2{\ensuremath{\mbox{#1}_{\mbox{\scriptsize$\pm$#2}}}}
\def\bms#1#2{\ensuremath{\mbox{\textbf{#1}}_{\mbox{\scriptsize$\pm$#2}}}}
\begin{tabular}{lllcccc}
\hline
\multirow{2}{*}{NFE}
& \multirow{2}{*}{Solver}
& \multirow{2}{*}{Method}
& \multicolumn{4}{c}{PSNR$\uparrow$/LPIPS$\downarrow$} \\
\cline{4-7}
& &
& \multicolumn{1}{c}{\shortstack{$4\times$ super\\resolution}}
& \multicolumn{1}{c}{\shortstack{Gaussian\\deblurring}}
& \multicolumn{1}{c}{\shortstack{motion\\deblurring}}
& \multicolumn{1}{c}{\shortstack{random\\inpainting}}\\
\hline
\multirow{12}{*}{8}
& \multirow{3}{*}{DiffPIR}
& Default
& \ms{26.34}{1.51}/\ms{0.322}{0.039}
& \ms{21.34}{5.19}/\ms{0.476}{0.156}
& \ms{21.78}{1.63}/\ms{0.485}{0.065}
& \ms{27.10}{0.69}/\ms{0.333}{0.032} \\
&
& LLE
& \ms{26.51}{1.60}/\ms{0.312}{0.033}
& \ms{25.70}{2.32}/\ms{0.339}{0.053}
& \ms{25.02}{2.31}/\ms{0.365}{0.040}
& \ms{27.17}{0.67}/\ms{0.328}{0.033} \\
&
& LIST
& \bms{26.64}{1.61}/\bms{0.292}{0.041}
& \bms{25.92}{2.34}/\bms{0.332}{0.077}
& \bms{25.58}{1.45}/\bms{0.332}{0.079}
& \bms{27.29}{0.69}/\bms{0.309}{0.046} \\
\cline{2-7}

& \multirow{3}{*}{DAPS}
& Default
& \ms{24.19}{0.69}/\ms{0.452}{0.071}
& \ms{24.27}{1.48}/\ms{0.386}{0.073}
& \ms{23.68}{0.95}/\ms{0.421}{0.074}
& \ms{25.33}{0.82}/\ms{0.328}{0.055} \\
&
& LLE
& \ms{24.37}{1.26}/\ms{0.555}{0.063}
& \ms{23.78}{1.61}/\ms{0.626}{0.063}
& \ms{24.05}{1.44}/\ms{0.375}{0.063}
& \ms{25.45}{0.79}/\ms{0.321}{0.055} \\
&
& LIST
& \bms{24.54}{0.72}/\bms{0.391}{0.071}
& \bms{24.50}{1.56}/\bms{0.334}{0.072}
& \bms{24.22}{1.04}/\bms{0.345}{0.080}
& \bms{25.62}{1.29}/\bms{0.234}{0.063} \\
\cline{2-7}

& \multirow{3}{*}{DDNM}
& Default
& \ms{23.84}{0.65}/\ms{0.585}{0.079}
& \ms{25.59}{2.27}/\ms{0.251}{0.063}
& \ms{27.60}{2.12}/\ms{0.199}{0.049}
& \ms{26.29}{1.49}/\ms{0.156}{0.033} \\
&
& LLE
& \ms{24.84}{0.93}/\ms{0.499}{0.079}
& \ms{25.54}{2.30}/\ms{0.250}{0.060}
& \ms{27.65}{2.14}/\ms{0.190}{0.048}
& \ms{27.12}{1.56}/\ms{0.160}{0.034} \\
&
& LIST
& \bms{24.97}{0.85}/\bms{0.485}{0.076}
& \bms{25.75}{2.36}/\bms{0.240}{0.067}
& \bms{27.93}{2.34}/\bms{0.180}{0.056}
& \bms{29.18}{1.68}/\bms{0.089}{0.024} \\
\cline{2-7}

& \multirow{3}{*}{DDRM}
& Default
& \ms{27.86}{1.82}/\ms{0.198}{0.045}
& \ms{25.45}{2.28}/\ms{0.257}{0.068}
& \ms{27.90}{2.12}/\ms{0.184}{0.053}
& \ms{26.32}{1.52}/\ms{0.163}{0.034} \\
&
& LLE
& \ms{27.79}{1.74}/\ms{0.268}{0.046}
& \ms{25.69}{2.23}/\ms{0.293}{0.081}
& \ms{28.04}{2.13}/\ms{0.175}{0.053}
& \ms{27.89}{1.44}/\ms{0.152}{0.034} \\
&
& LIST
& \bms{28.02}{1.80}/\bms{0.186}{0.043}
& \bms{25.79}{2.36}/\bms{0.248}{0.069}
& \bms{28.45}{2.38}/\bms{0.172}{0.054}
& \bms{28.13}{2.07}/\bms{0.120}{0.040} \\
\hline

\multirow{12}{*}{5}
& \multirow{3}{*}{DiffPIR}
& Default
& \ms{25.28}{1.73}/\ms{0.379}{0.056}
& \ms{13.92}{2.94}/\ms{0.722}{0.091}
& \ms{22.73}{0.92}/\ms{0.475}{0.046}
& \ms{24.78}{0.94}/\ms{0.422}{0.032} \\
&
& LLE
& \bms{25.89}{1.57}/\ms{0.356}{0.036}
& \ms{24.39}{2.42}/\ms{0.394}{0.054}
& \ms{25.65}{2.08}/\ms{0.368}{0.040}
& \ms{25.58}{0.78}/\ms{0.391}{0.033} \\
&
& LIST
& \ms{25.83}{1.79}/\bms{0.324}{0.059}
& \bms{25.14}{2.13}/\bms{0.376}{0.063}
& \bms{25.78}{1.39}/\bms{0.348}{0.072}
& \bms{25.87}{0.99}/\bms{0.374}{0.057} \\
\cline{2-7}

& \multirow{3}{*}{DAPS}
& Default
& \ms{23.15}{0.59}/\ms{0.502}{0.072}
& \ms{23.55}{1.30}/\ms{0.455}{0.081}
& \ms{22.29}{0.80}/\ms{0.528}{0.081}
& \ms{23.04}{0.89}/\ms{0.460}{0.062} \\
&
& LLE
& \bms{24.38}{1.22}/\ms{0.543}{0.061}
& \ms{24.02}{1.60}/\ms{0.443}{0.078}
& \ms{22.51}{1.17}/\ms{0.488}{0.070}
& \ms{23.68}{0.90}/\ms{0.419}{0.061} \\
&
& LIST
& \ms{23.78}{0.57}/\bms{0.486}{0.073}
& \bms{24.12}{1.38}/\bms{0.411}{0.079}
& \bms{22.82}{0.93}/\bms{0.465}{0.093}
& \bms{23.83}{1.18}/\bms{0.402}{0.071} \\
\cline{2-7}

& \multirow{3}{*}{DDNM}
& Default
& \ms{23.96}{0.66}/\ms{0.592}{0.078}
& \ms{25.22}{2.16}/\ms{0.269}{0.065}
& \ms{26.94}{2.03}/\ms{0.219}{0.052}
& \ms{22.65}{1.32}/\ms{0.222}{0.049} \\
&
& LLE
& \ms{24.79}{0.92}/\ms{0.521}{0.075}
& \ms{25.26}{2.20}/\ms{0.259}{0.063}
& \ms{27.01}{2.06}/\ms{0.210}{0.051}
& \bms{25.11}{1.47}/\ms{0.183}{0.041} \\
&
& LIST
& \bms{25.01}{0.85}/\bms{0.488}{0.075}
& \bms{25.64}{2.32}/\bms{0.257}{0.067}
& \bms{27.74}{2.14}/\bms{0.196}{0.048}
& \ms{24.92}{1.36}/\bms{0.164}{0.040} \\
\cline{2-7}

& \multirow{3}{*}{DDRM}
& Default
& \ms{27.36}{1.71}/\ms{0.203}{0.043}
& \ms{25.28}{2.15}/\ms{0.271}{0.069}
& \ms{27.27}{1.94}/\ms{0.209}{0.054}
& \ms{23.38}{1.28}/\ms{0.217}{0.042} \\
&
& LLE
& \ms{27.24}{1.64}/\ms{0.293}{0.045}
& \ms{24.96}{2.01}/\ms{0.363}{0.087}
& \ms{27.32}{1.95}/\ms{0.199}{0.054}
& \bms{25.72}{1.22}/\ms{0.235}{0.047} \\
&
& LIST
& \bms{27.71}{1.77}/\bms{0.199}{0.044}
& \bms{25.62}{2.33}/\bms{0.268}{0.067}
& \bms{27.95}{2.58}/\bms{0.194}{0.064}
& \ms{25.61}{1.55}/\bms{0.161}{0.037} \\
\hline
\end{tabular}
\endgroup
\end{table*}

\begin{table*}[t]
\centering
\caption{Quantitative comparison on ImageNet at 5 and 8 NFEs. The standard deviations are reported and best results are \textbf{bold}.}
\label{tab:imagenet-results}
\begingroup
\setlength{\tabcolsep}{5pt}
\renewcommand{\arraystretch}{1.08}
\small
\def\ms#1#2{\ensuremath{\mbox{#1}_{\mbox{\scriptsize$\pm$#2}}}}
\def\bms#1#2{\ensuremath{\mbox{\textbf{#1}}_{\mbox{\scriptsize$\pm$#2}}}}
\begin{tabular}{lllcccc}
\hline
\multirow{2}{*}{NFE}
& \multirow{2}{*}{Solver}
& \multirow{2}{*}{Method}
& \multicolumn{4}{c}{PSNR$\uparrow$/LPIPS$\downarrow$} \\
\cline{4-7}
& &
& \multicolumn{1}{c}{\shortstack{$4\times$ super\\resolution}}
& \multicolumn{1}{c}{\shortstack{Gaussian\\deblurring}}
& \multicolumn{1}{c}{\shortstack{motion\\deblurring}}
& \multicolumn{1}{c}{\shortstack{random\\inpainting}}\\
\hline

\multirow{12}{*}{8}
& \multirow{3}{*}{DiffPIR}
& Default
& \ms{23.43}{2.72}/\ms{0.440}{0.061}
& \ms{14.95}{1.80}/\ms{0.667}{0.064}
& \ms{18.12}{1.78}/\ms{0.586}{0.074}
& \ms{24.81}{1.89}/\ms{0.329}{0.058} \\
&
& LLE
& \ms{23.44}{2.89}/\ms{0.415}{0.071}
& \ms{21.86}{2.68}/\ms{0.554}{0.094}
& \bms{22.26}{2.95}/\ms{0.511}{0.090}
& \ms{24.86}{1.90}/\ms{0.324}{0.058} \\
&
& LIST
& \bms{23.67}{2.89}/\bms{0.402}{0.071}
& \bms{21.95}{2.58}/\bms{0.531}{0.085}
& \ms{22.07}{2.20}/\bms{0.499}{0.070}
& \bms{25.33}{1.88}/\bms{0.302}{0.059} \\
\cline{2-7}

& \multirow{3}{*}{DAPS}
& Default
& \ms{21.55}{1.76}/\ms{0.615}{0.106}
& \ms{21.21}{2.47}/\ms{0.661}{0.135}
& \ms{21.30}{1.85}/\ms{0.544}{0.110}
& \ms{23.01}{1.72}/\ms{0.321}{0.100} \\
&
& LLE
& \ms{21.86}{2.18}/\ms{0.664}{0.113}
& \ms{20.93}{2.54}/\ms{0.798}{0.126}
& \ms{21.84}{2.45}/\ms{0.527}{0.120}
& \ms{23.14}{1.72}/\ms{0.314}{0.100} \\
&
& LIST
& \bms{21.90}{1.87}/\bms{0.569}{0.109}
& \bms{21.47}{2.41}/\bms{0.615}{0.117}
& \bms{22.03}{1.92}/\bms{0.463}{0.107}
& \bms{23.52}{1.71}/\bms{0.248}{0.116} \\
\cline{2-7}

& \multirow{3}{*}{DDNM}
& Default
& \ms{21.86}{1.74}/\ms{0.710}{0.122}
& \ms{21.94}{2.75}/\ms{0.568}{0.178}
& \ms{23.76}{3.11}/\ms{0.370}{0.129}
& \ms{22.90}{2.35}/\ms{0.270}{0.085} \\
&
& LLE
& \ms{22.40}{2.14}/\ms{0.639}{0.134}
& \ms{21.99}{2.75}/\ms{0.548}{0.177}
& \ms{23.78}{3.12}/\ms{0.356}{0.126}
& \ms{24.16}{2.65}/\ms{0.222}{0.074} \\
&
& LIST
& \bms{22.52}{2.12}/\bms{0.622}{0.130}
& \bms{22.26}{2.68}/\bms{0.532}{0.165}
& \bms{24.11}{3.37}/\bms{0.332}{0.135}
& \bms{24.36}{2.65}/\bms{0.194}{0.078} \\
\cline{2-7}

& \multirow{3}{*}{DDRM}
& Default
& \ms{23.69}{3.03}/\ms{0.422}{0.136}
& \ms{22.09}{2.76}/\ms{0.576}{0.179}
& \ms{24.48}{3.10}/\ms{0.331}{0.155}
& \ms{22.98}{2.42}/\ms{0.261}{0.089} \\
&
& LLE
& \ms{23.71}{2.97}/\ms{0.430}{0.131}
& \ms{21.98}{2.72}/\ms{0.609}{0.171}
& \ms{24.47}{3.08}/\ms{0.299}{0.143}
& \ms{23.86}{2.17}/\ms{0.301}{0.122} \\
&
& LIST
& \bms{23.94}{2.98}/\bms{0.401}{0.131}
& \bms{22.45}{2.76}/\bms{0.548}{0.177}
& \bms{24.93}{3.32}/\bms{0.297}{0.164}
& \bms{24.63}{2.73}/\bms{0.180}{0.066} \\

\hline

\multirow{12}{*}{5}
& \multirow{3}{*}{DiffPIR}
& Default
& \ms{23.05}{2.49}/\ms{0.479}{0.057}
& \ms{11.11}{1.30}/\ms{0.730}{0.048}
& \ms{13.18}{1.06}/\ms{0.697}{0.062}
& \ms{23.45}{1.75}/\ms{0.384}{0.059} \\
&
& LLE
& \ms{23.22}{2.74}/\ms{0.447}{0.063}
& \ms{19.39}{2.46}/\ms{0.660}{0.078}
& \ms{18.13}{2.36}/\ms{0.591}{0.069}
& \ms{23.14}{1.93}/\ms{0.378}{0.057} \\
&
& LIST
& \bms{23.36}{2.73}/\bms{0.438}{0.059}
& \bms{19.68}{2.00}/\bms{0.629}{0.048}
& \bms{18.78}{1.28}/\bms{0.586}{0.064}
& \bms{23.72}{1.75}/\bms{0.377}{0.060} \\
\cline{2-7}

& \multirow{3}{*}{DAPS}
& Default
& \ms{21.24}{1.65}/\ms{0.603}{0.101}
& \ms{20.89}{2.34}/\ms{0.688}{0.133}
& \ms{20.46}{1.58}/\ms{0.584}{0.109}
& \ms{21.08}{1.36}/\ms{0.468}{0.120} \\
&
& LLE
& \bms{21.74}{2.14}/\ms{0.655}{0.111}
& \ms{20.86}{2.47}/\ms{0.811}{0.121}
& \bms{20.94}{2.15}/\ms{0.562}{0.114}
& \ms{21.53}{1.56}/\ms{0.421}{0.106} \\
&
& LIST
& \ms{21.64}{1.84}/\bms{0.572}{0.105}
& \bms{21.12}{2.42}/\bms{0.661}{0.121}
& \ms{20.89}{1.72}/\bms{0.531}{0.104}
& \bms{21.67}{1.55}/\bms{0.411}{0.119} \\
\cline{2-7}

& \multirow{3}{*}{DDNM}
& Default
& \ms{21.62}{1.79}/\ms{0.719}{0.122}
& \ms{21.77}{2.66}/\ms{0.592}{0.172}
& \ms{23.30}{2.93}/\ms{0.394}{0.132}
& \ms{20.15}{1.74}/\ms{0.446}{0.127} \\
&
& LLE
& \ms{22.20}{2.13}/\ms{0.667}{0.129}
& \ms{21.79}{2.68}/\ms{0.577}{0.170}
& \ms{23.34}{2.95}/\ms{0.388}{0.127}
& \bms{22.12}{2.16}/\ms{0.356}{0.091} \\
&
& LIST
& \bms{22.34}{2.11}/\bms{0.640}{0.130}
& \bms{21.96}{2.64}/\bms{0.543}{0.164}
& \bms{23.82}{3.19}/\bms{0.380}{0.130}
& \ms{21.62}{1.97}/\bms{0.326}{0.100} \\
\cline{2-7}

& \multirow{3}{*}{DDRM}
& Default
& \ms{23.32}{2.87}/\ms{0.429}{0.126}
& \ms{21.76}{2.66}/\ms{0.602}{0.172}
& \ms{23.74}{2.90}/\ms{0.357}{0.150}
& \ms{20.78}{1.87}/\ms{0.393}{0.104} \\
&
& LLE
& \ms{23.45}{2.84}/\ms{0.457}{0.127}
& \ms{21.76}{2.62}/\ms{0.608}{0.153}
& \ms{24.47}{2.88}/\ms{0.339}{0.138}
& \ms{22.02}{1.85}/\ms{0.352}{0.113} \\
&
& LIST
& \bms{23.88}{2.95}/\bms{0.404}{0.130}
& \bms{22.35}{2.75}/\bms{0.560}{0.178}
& \bms{24.72}{3.30}/\bms{0.329}{0.170}
& \bms{22.48}{2.13}/\bms{0.292}{0.088} \\
\hline
\end{tabular}
\endgroup
\end{table*}

\subsection{Experimental Setup}
We consider $4\times$ super-resolution, Gaussian deblurring, motion deblurring, and 50\% random inpainting under additive white Gaussian measurement noise with $\sigma_{\mathrm{y}}=0.05$, following established inverse-problem protocols~\cite{zhang2025lle,zhang2025improving,zhu2023denoising}. We use 2,000 training images from each of FFHQ~\cite{karras2019ffhq} and ImageNet~\cite{deng2009imagenet}, with all images resized to $256\times256$. Following common diffusion inverse-problem evaluation protocols~\cite{zhang2025improving,zhu2023denoising}, we evaluate on disjoint sets of 100 images per dataset and report the mean and standard deviation of peak signal-to-noise ratio (PSNR)~\cite{hore2010image} and LPIPS~\cite{zhang2018lpips}. We evaluate LIST with four inverse-problem solvers: DiffPIR~\cite{zhu2023denoising}, DAPS~\cite{zhang2025improving}, DDNM~\cite{wang2023ddnm}, and DDRM~\cite{kawar2022ddrm}. For each solver, we compare its default timestep schedule with LLE~\cite{zhang2025lle} and LIST. All scheduling strategies use the same frozen pretrained diffusion model and the recommended solver parameters. We fix the initial noise across scheduling strategies for each test instance and setting. We set $\omega=1.0$ and $\lambda_{\mathrm{div}}=0.01$. For 5 NFEs, we use $K=5$ with $\{\rho_k\}_{k=1}^{5}=\{0.5,0.8,1.0,2.0,7.0\}$, and for all other budgets, we use $K=8$ with $\{\rho_k\}_{k=1}^{8}=\{0.1,0.5,0.8,1.0,3.0,5.0,7.0,10.0\}$. The predictor is trained for 5,000 steps with batch size $B=8$ on four NVIDIA RTX 4090 GPUs. Additional implementation details, including the template-selection strategy and analysis, are provided in the appendix. Our code is publicly available at \url{https://github.com/Dugehude/LIST}.

\subsection{Main Results}
\begin{figure}[t]
    \centering
    \includegraphics[width=1.0\linewidth]{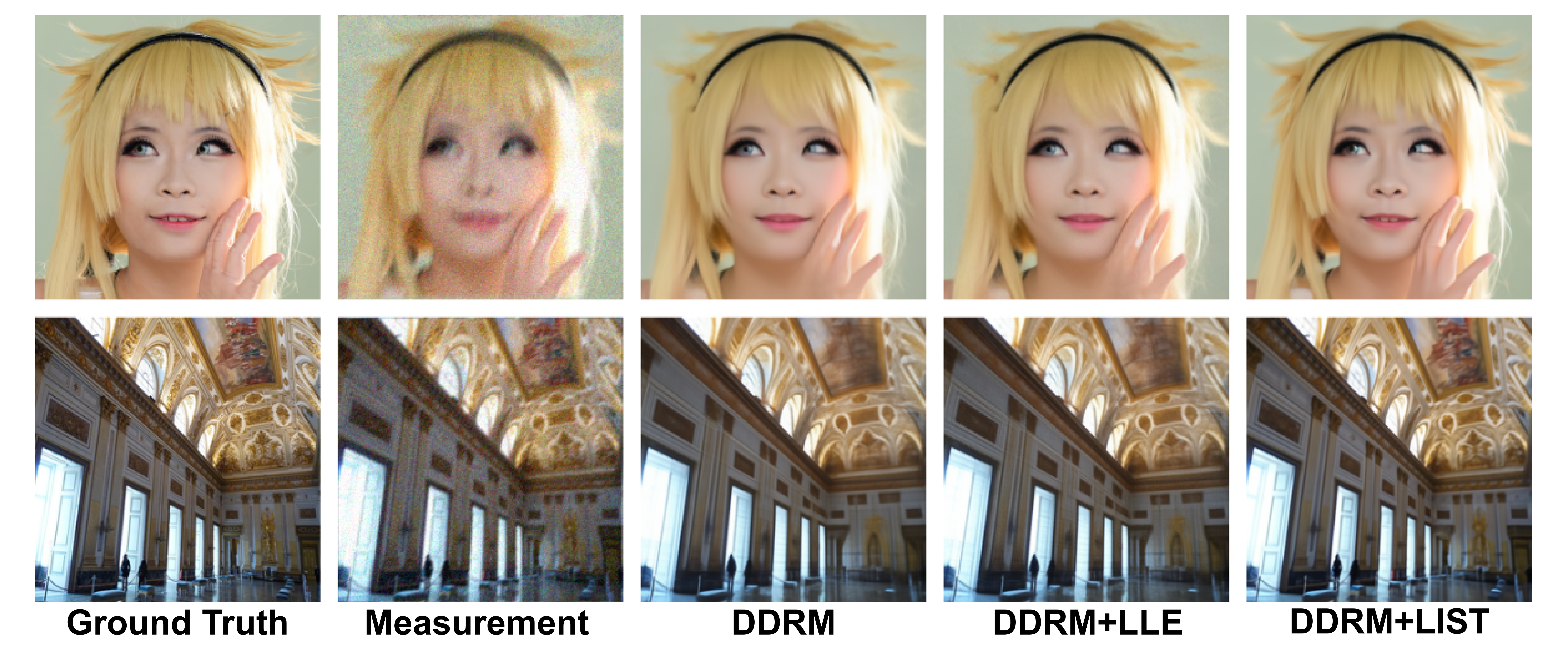}
    \caption{Qualitative comparison on motion deblurring with DDRM at 5 NFEs on FFHQ and ImageNet examples.}
    \label{fig:qualitative}
\end{figure}

Tables~\ref{tab:ffhq-results} and~\ref{tab:imagenet-results} report results at 5 and 8 NFEs. Results at 10 and 15 NFEs are provided in the appendix.
Across both datasets and all four solvers, LIST improves on the default schedule for every task. Compared with LLE, LIST achieves higher PSNR in most settings and lower LPIPS in every setting reported. The consistent perceptual gains indicate that instance-specific timestep allocation is useful when the reverse trajectory is compressed. We emphasize the overall trend rather than isolated numerical differences as reconstruction quality in inverse problems is not fully characterized by a single metric.
Figure~\ref{fig:qualitative} provides a qualitative comparison for motion deblurring and additional qualitative comparisons are provided in the appendix. In the examples shown in Figure~\ref{fig:qualitative}, LIST retains finer facial and architectural structures and produces reconstructions that more closely match the reference images than the default schedule and LLE. In addition, results on unseen inpainting ratios and a nonlinear inverse problem are provided in the appendix.

\subsection{Further Analysis}
Table~\ref{tab:list-ablation} isolates instance conditioning, the template-mixture parameterization, and diversity regularization. Global timestep directly learns one schedule shared by all instances, while Global mixture learns one shared set of template weights. Direct regression predicts the schedule in the raw timestep space. Oracle optimizes each instance using its ground-truth image and serves only as an analytical reference. The shared global schedules outperform the default solver, showing that schedule choice matters even without instance conditioning. Direct regression, with or without diversity, and LIST without diversity show little sensitivity to schedule exchange, suggesting that these variants do not capture useful instance-level allocation. Table~\ref{tab:list-ablation} further reports the $\Delta$PSNR metric, calculated with a random permutation of the predicted scheduling schemes across all evaluated images, as the PSNR after the permutation minus the original PSNR. More negative schedule-exchange $\Delta$PSNR indicates stronger instance specificity. LIST with diversity achieves the best non-oracle reconstruction and a substantially larger exchange drop, supporting both components. More ablation studies, hyperparameter analyses, and time analyses are provided in the appendix.

\begin{table}[t]
    \centering
    \caption{Ablation on FFHQ Gaussian deblurring with DiffPIR at 8 NFEs. Con., Tem., and Div. denote instance conditioning, template mixtures, and diversity regularization.}
    \label{tab:list-ablation}
    \def\ms#1#2{\ensuremath{\mbox{#1}_{\mbox{\scriptsize$\pm$#2}}}}
    \def\bms#1#2{\ensuremath{\mbox{\textbf{#1}}_{\mbox{\scriptsize$\pm$#2}}}}
    \setlength{\tabcolsep}{1.5pt}
    \renewcommand{\arraystretch}{1.08}
    \small
    \begin{tabular}{@{}lccc cc@{}}
        \toprule
        Method & Con. & Tem. & Div.  & PSNR$\uparrow$ & $\Delta$PSNR \\
        \midrule
        DiffPIR
            & \ding{55} & \ding{55} & \ding{55}
            & \ms{21.34}{5.19} & -- \\
        Oracle
            & \ding{55} & \ding{55} & \ding{55}
            & \ms{26.78}{1.92} & \ms{-1.24}{0.52} \\
        \midrule
        Global timestep
            & \ding{55} & \ding{55} & \ding{55}
            & \ms{25.62}{2.28} & -- \\
        Global mixture
            & \ding{55} & \ding{51} & \ding{55}
            & \ms{25.61}{2.30} & -- \\
        Direct regression
            & \ding{51} & \ding{55} & \ding{55}
            & \ms{25.76}{2.27} & \ms{-0.04}{0.12} \\
        Direct regression
            & \ding{51} & \ding{55} & \ding{51}
            & \ms{25.79}{2.27} & \ms{-0.08}{0.10} \\
        LIST w/o Div.
            & \ding{51} & \ding{51} & \ding{55}
            & \ms{25.74}{2.26} & \ms{-0.05}{0.10} \\
        LIST
            & \ding{51} & \ding{51} & \ding{51}
            & \bms{25.95}{2.30} & \bms{-0.43}{0.27} \\
        \bottomrule
    \end{tabular}
\end{table}

\section{Conclusion}

This work studied instance-specific timestep scheduling for few-step diffusion inverse problems.
Our analysis showed that different inverse instances may benefit from different allocations of the sampling budget, while direct regression tends to collapse to a shared schedule.
LIST parameterizes timestep schedules through mixtures of fixed templates, allowing the diversity regularizer to act on the allocation of the sampling budget rather than individual timestep values.
Experimental results demonstrate that LIST improves reconstruction quality without modifying the underlying solver or additional diffusion NFEs.

\appendices

\section{Details of the Motivating Analysis}
\label{sec:supp-motivation}

\subsection{Oracle Schedule Optimization}
\label{sec:supp-oracle}

Let \(N\) denote the number of reverse steps. Following Eq.~\eqref{eq:timestep-schedule}, a valid schedule \(\mathbf{t}=(t_0,\ldots,t_N)^{\top}\) belongs to
\begin{equation}
    \Omega_N
    =
    \left\{
        \mathbf{t}
        \,\middle|\,
        t_0=1,
        \;
        t_N=0,
        \;
        t_{i-1}>t_{i},
        \;
        i=1,\ldots,N
    \right\}.
    \label{eq:supp-valid-schedules}
\end{equation}
The oracle of Eq.~\eqref{eq:oracle-schedule} minimizes the reconstruction objective over \(\Omega_N\) separately for each inverse instance.
To keep this constrained problem unconstrained, we optimize a free vector \(\mathbf{o}=(o_1,\ldots,o_N)^{\top}\in\mathbb{R}^{N}\) and map it to normalized interval widths
\begin{equation}
    q_i
    =
    \frac{
        \exp(o_i)
    }{
        \sum_{\ell=1}^{N}\exp(o_{\ell})
    },
    \qquad
    i=1,\ldots,N,
    \label{eq:supp-interval-widths}
\end{equation}
where \(q_i\) is the width of the interval between two adjacent time points. The schedule is then
\begin{equation}
    t_0=1,
    \qquad
    t_i
    =
    1-\sum_{\ell=1}^{i}q_{\ell},
    \qquad
    i=1,\ldots,N.
    \label{eq:supp-oracle-schedule}
\end{equation}
Every \(q_i\) is strictly positive and the widths sum to one, hence Eq.~\eqref{eq:supp-oracle-schedule} yields \(t_0=1\), \(t_N=0\), and \(t_{i-1}>t_i\), that is, \(\mathbf{t}\in\Omega_N\) for any \(\mathbf{o}\in\mathbb{R}^{N}\).

Let \(\x_{t_N}(\mathbf{t})\) denote the reconstruction returned by the inverse solver under \(\mathbf{t}\) and let \(\x^{*}\) denote the ground-truth image. We restate the objective of Eq.~\eqref{eq:reconstruction-loss},
\begin{equation}
    \mathcal{L}_{\mathrm{rec}}(\mathbf{t})
    =
    \left\|
        \x_{t_N}(\mathbf{t})-\x^{*}
    \right\|_2
    +
    \omega\mathrm{LPIPS}
    \left(
        \x_{t_N}(\mathbf{t}),
        \x^{*}
    \right),
    \label{eq:supp-reconstruction-loss}
\end{equation}
with \(\omega=1.0\) as in all other experiments.
We optimize \(\mathbf{o}\) for 1,000 steps with AdamW by backpropagating \(\mathcal{L}_{\mathrm{rec}}\) through the unrolled reconstruction process, while the pretrained diffusion model and the solver remain fixed. The learning rate and the weight decay are both \(10^{-4}\), and all remaining AdamW options use the PyTorch defaults. Activation checkpointing is enabled to reduce memory usage. We take the iterate of the final optimization step and do not perform checkpoint selection.

The oracle results of Figures~\ref{fig:schedule-comparison}(a) and~\ref{fig:schedule-comparison}(d) use DiffPIR~\cite{zhu2023denoising} with \(N=20\) reverse steps on \(4\times\) super-resolution on FFHQ~\cite{karras2019ffhq}, whereas the oracle results reported in Figure~\ref{fig:supp-schedule-variation} and in Table~\ref{tab:list-ablation} use DiffPIR with \(N=8\) on Gaussian deblurring on FFHQ.
Two properties of this procedure should be kept in mind when reading the corresponding figures. First, the objective requires the ground-truth image, and the oracle is therefore an analysis tool rather than a usable method. Second, \(\mathcal{L}_{\mathrm{rec}}\) is not convex in \(\mathbf{o}\), hence the optimization returns a stationary point that depends on the initialization and is not claimed to be a global minimizer of Eq.~\eqref{eq:oracle-schedule}. The schedules shown are therefore evidence that instance-dependent schedules with clearly lower reconstruction error exist, not a characterization of the optimal schedule of each instance.

\subsection{Direct-Regression Baseline}
\label{sec:supp-direct}

The direct predictor \(\Gamma_{\xi}(\x_{0\mid t_0},\hat{\x}_{0\mid t_0})\) of Eq.~\eqref{eq:direct-timestep-predictor}, with trainable parameters \(\xi\), receives the same two inputs as LIST, namely the initial Tweedie estimate \(\x_{0\mid t_0}\) and its measurement-corrected counterpart \(\hat{\x}_{0\mid t_0}\), and uses the same convolutional backbone described in Appendix~\ref{sec:supp-predictor}. Only the output head differs: Its final linear layer has \(N\) outputs, which are interpreted as the vector \(\mathbf{o}\) and converted into a schedule by Eqs.~\eqref{eq:supp-interval-widths} and~\eqref{eq:supp-oracle-schedule}. Every prediction therefore lies in \(\Omega_N\), exactly as for LIST, and the two predictors differ only in how the schedule is parameterized. A small lower bound on the interval widths is enforced during training to avoid numerical instability.

The direct predictor is trained on the same images, forward operators, and measurements as LIST, with the same optimizer settings: Batch size \(B=8\), 5,000 optimization steps, AdamW with a learning rate of \(10^{-4}\) and a weight decay of \(10^{-4}\), and the PyTorch defaults for the remaining options. Gradients are obtained by backpropagating \(\mathcal{L}_{\mathrm{rec}}\) through the unrolled solver. We use the final training iterate and do not perform validation-based checkpoint selection.

\subsection{Schedule-Exchange Protocol}
\label{sec:supp-exchange}

The schedule-exchange experiment measures how much a predicted schedule is tied to the instance it was predicted for. We first predict a schedule for every evaluation instance. The evaluation instances are then randomly paired, and each instance is reconstructed a second time with the schedule predicted for its paired instance. The image, the measurement, the forward operator, the initial noisy state, the solver parameters, and all remaining sources of randomness are kept identical to the original run, such that the schedule is the only quantity that changes. We report
\begin{equation}
    \Delta\mathrm{PSNR}
    =
    \mathrm{PSNR}_{\mathrm{exchanged}}
    -
    \mathrm{PSNR}_{\mathrm{original}},
    \label{eq:supp-delta-psnr}
\end{equation}
averaged over the evaluation set, where a more negative value indicates a schedule that is more specific to its own instance.

The corresponding measurements are reported in Table~\ref{tab:list-ablation} for FFHQ Gaussian deblurring with DiffPIR at 8 NFEs. Exchanging the schedules produced by direct regression changes PSNR by \(-0.04\) dB, and by \(-0.08\) dB when the same baseline is trained with the diversity regularizer, whereas exchanging the schedules produced by LIST changes PSNR by \(-0.43\) dB. Reconstruction quality is thus almost unaffected when the schedules of the direct-regression baseline are permuted across instances, which supports the reading that its residual instance-to-instance differences act as small perturbations rather than as instance-specific adaptation.

\subsection{Schedule Variation in an Additional Setting}
\label{sec:supp-oracle-additional}

\begin{figure*}[t]
    \centering
    \includegraphics[width=0.32\textwidth]{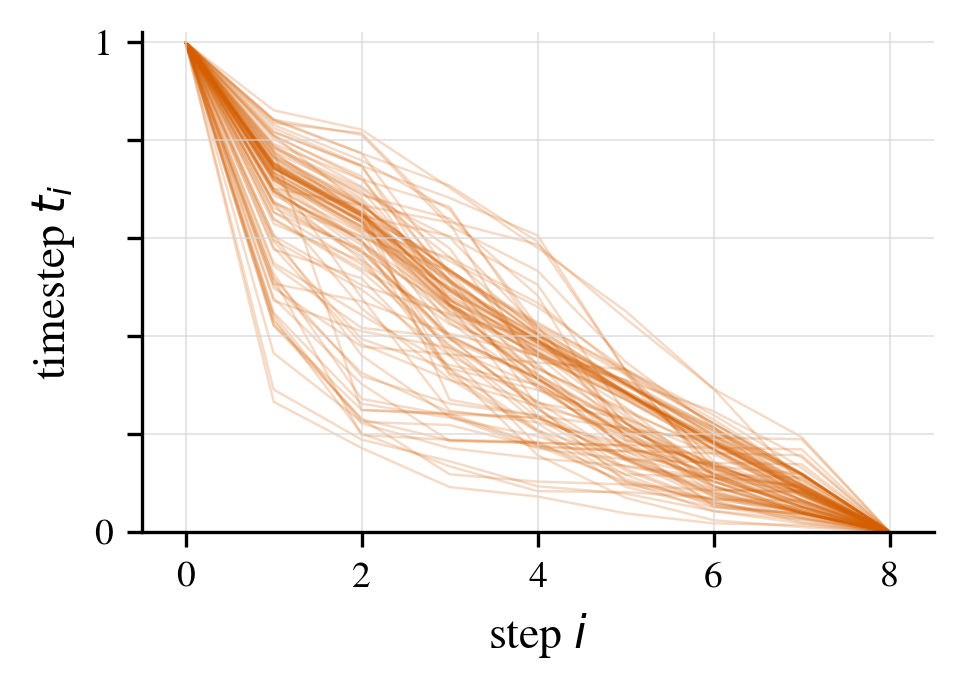}\hfill
    \includegraphics[width=0.32\textwidth]{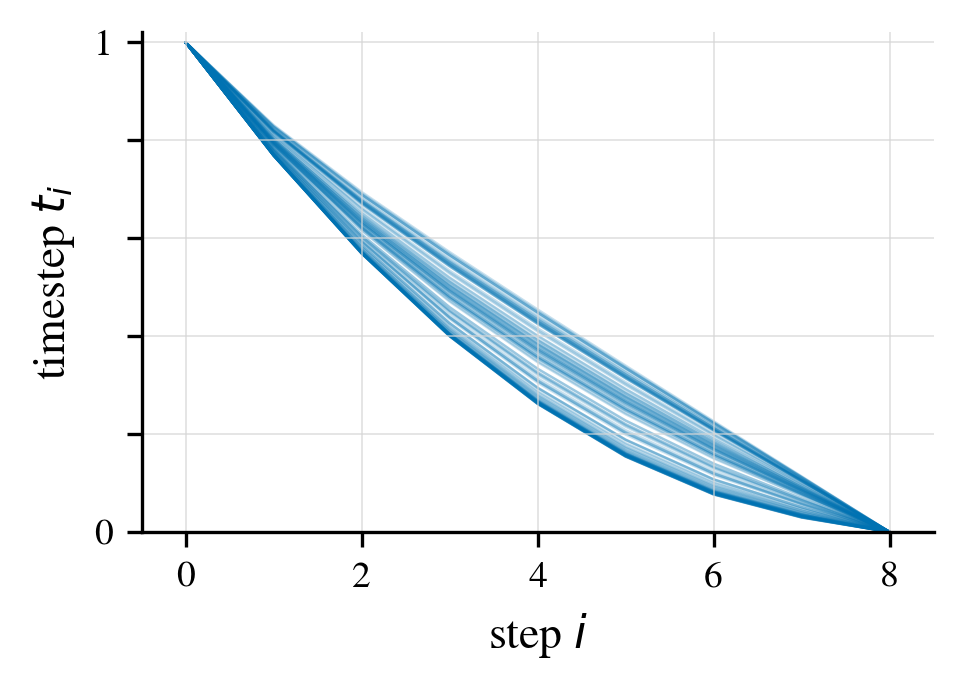}\hfill
    \includegraphics[width=0.32\textwidth]{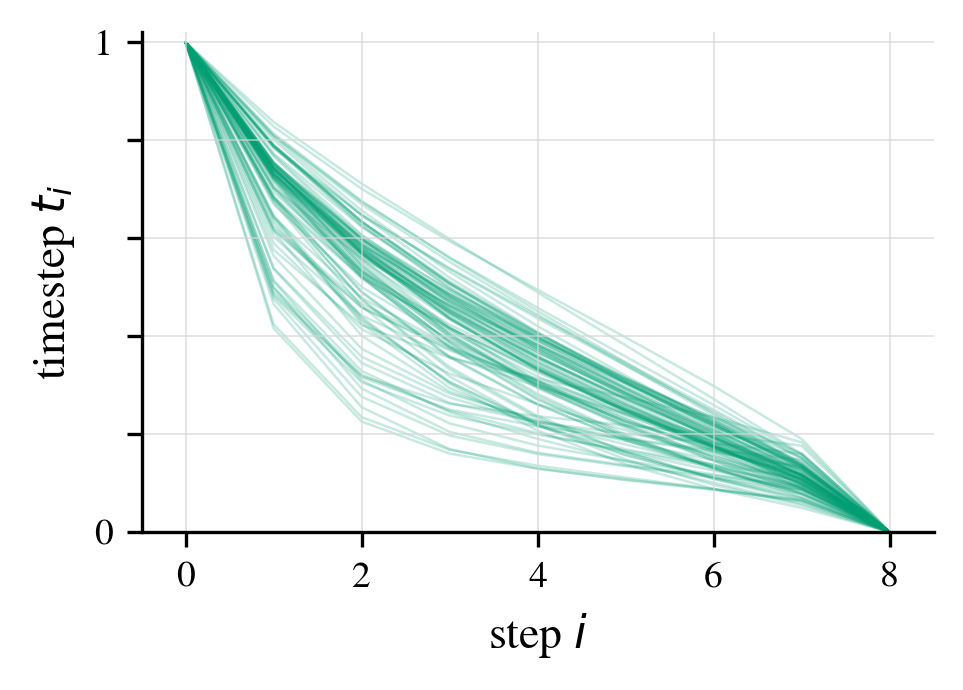}

    \parbox[t]{0.32\textwidth}{\centering\small \textbf{(a)} Oracle}\hfill
    \parbox[t]{0.32\textwidth}{\centering\small \textbf{(b)} Direct regression}\hfill
    \parbox[t]{0.32\textwidth}{\centering\small \textbf{(c)} LIST}
    \caption{
        Timestep schedules for FFHQ Gaussian deblurring with DiffPIR at 8 NFEs. Each curve corresponds to one evaluation instance, and the panels follow the same order as Figure~\ref{fig:schedule-comparison}(a)--(c).
    }
    \label{fig:supp-schedule-variation}
\end{figure*}

Figure~\ref{fig:supp-schedule-variation} repeats the comparison of Figure~\ref{fig:schedule-comparison}(a)--(c) in a setting that differs in both the forward operator and the sampling budget, namely Gaussian deblurring with DiffPIR at 8 NFEs on FFHQ. Each curve corresponds to one evaluation instance. As in Section~\ref{sec:motivating-analysis}, the oracle schedules vary noticeably across instances and the schedules predicted by LIST also vary across instances, whereas the schedules predicted by direct regression form a visibly more concentrated family. This is consistent with the observation reported in Section~\ref{sec:motivating-analysis}.

\section{Method Details}
\label{sec:supp-method}

\subsection{Predictor Architecture}
\label{sec:supp-predictor}

The predictor receives the two estimates produced by the first denoising and correction operations of the solver. They are concatenated along the channel dimension together with their difference,
\begin{equation}
    \mathbf{u}
    =
    \left[
        \x_{0\mid t_0},
        \;
        \hat{\x}_{0\mid t_0},
        \;
        \hat{\x}_{0\mid t_0}-\x_{0\mid t_0}
    \right],
    \label{eq:supp-predictor-input}
\end{equation}
which gives nine channels for RGB images.

The backbone is a small convolutional encoder. The input layer is a \(3\times3\) convolution from 9 to 32 channels, followed by group normalization with 8 groups and a SiLU activation. Four residual blocks with stride 2 map the channel dimension from 32 to 64, from 64 to 128, from 128 to 256, and from 256 to 256. Each block contains two \(3\times3\) convolutions, group normalization, and SiLU activations. When the spatial or channel dimensions change, the residual branch uses a \(1\times1\) convolution with stride 2 followed by group normalization. For a \(256\times256\) input, the four stride-2 blocks reduce the spatial resolution to \(16\times16\). Global average pooling then produces a 256-dimensional feature, which a linear layer maps to 128 dimensions followed by a SiLU activation.

The two predictors differ only in the output head. For LIST, a final linear layer maps the 128-dimensional feature to \(K\) logits, and the mixture weights of Eq.~\eqref{eq:predict-mixture-weights} are
\begin{equation}
    \mathbf{p}
    =
    \mathrm{softmax}
    \left(
        \Phi_{\zeta}
        \left(
            \x_{0\mid t_0},
            \hat{\x}_{0\mid t_0}
        \right)
    \right)
    \in
    \mathbb{R}^{K},
    \label{eq:supp-predictor}
\end{equation}
where \(\mathbf{p}=(p_1,\ldots,p_K)^{\top}\) and \(\zeta\) denotes the trainable parameters. For the direct-regression baseline of Appendix~\ref{sec:supp-direct}, the final linear layer instead has \(N\) outputs.

Table~\ref{tab:supp-parameters} compares the size of the predictor with that of the pretrained diffusion model. The predictor has 2.49M parameters, all of which are trainable, which is 2.66\% of the FFHQ prior and 0.45\% of the ImageNet prior. Only the final linear layer depends on the sampling budget, contributing \(128K+K\) parameters, hence the size of the predictor is essentially unchanged across the banks used here. The predictor is evaluated once per reconstruction, on quantities the solver has already computed, and therefore adds no diffusion NFE.

We further measure the computational cost with DiffPIR at 8 NFEs on FFHQ. On a single NVIDIA RTX 4090 GPU, inference takes 174 ms per image with the default schedule and 176 ms per image with LIST, an overhead of about 1\%. Training the predictor for 5,000 steps on four NVIDIA RTX 4090 GPUs takes about 76 min, and the resulting predictor is shared by all four forward operators, whereas LLE~\cite{zhang2025lle} requires about 15 min of training per forward operator, that is, about 60 min for the four operators.

\begin{table}[t]
    \centering
    \caption{Number of parameters of the timestep predictor and of the pretrained diffusion model, reported at 5 NFEs. All parameters of the predictor are trainable, and the diffusion model is frozen.}
    \label{tab:supp-parameters}
    \small
    \begin{tabular}{@{}lrrr@{}}
        \toprule
        Dataset & Predictor & Diffusion model & Ratio \\
        \midrule
        FFHQ     & 2.49M & 93.56M  & 2.66\% \\
        ImageNet & 2.49M & 552.81M & 0.45\% \\
        \bottomrule
    \end{tabular}
\end{table}

\subsection{Template Bank}
\label{sec:supp-template-selection}

Following Eqs.~\eqref{eq:template-bank} and~\eqref{eq:schedule-template}, the \(k\)-th template is
\begin{equation}
    \widetilde t_{i}^{(k)}
    =
    \left(
        1-\frac{i}{N}
    \right)^{\rho_k},
    \quad
    i=0,\ldots,N,
    \quad
    k=1,\ldots,K,
    \label{eq:supp-template}
\end{equation}
with distinct exponents \(\rho_k>0\), and the bank and the predicted schedule are
\begin{equation}
    \mathbf{T}
    =
    \left[
        \widetilde{\mathbf{t}}^{(1)},\ldots,\widetilde{\mathbf{t}}^{(K)}
    \right]
    \in\mathbb{R}^{(N+1)\times K},
    \qquad
    \mathbf{t}
    =
    \mathbf{T}\mathbf{p}.
    \label{eq:supp-template-bank}
\end{equation}
Every template satisfies \(\widetilde t_{0}^{(k)}=1\), \(\widetilde t_{N}^{(k)}=0\), and \(\widetilde t_{i-1}^{(k)}>\widetilde t_{i}^{(k)}\), and the softmax of Eq.~\eqref{eq:supp-predictor} returns strictly positive weights that sum to one. A predicted schedule is therefore a convex combination of strictly decreasing sequences with common endpoints, which preserves both the endpoints and the strict ordering, hence \(\mathbf{t}\in\Omega_N\) without any projection or clipping.

We use two banks. At 5 NFEs we set \(K=5\) with
\begin{equation}
    \{\rho_k\}_{k=1}^{5}
    =
    \{0.5,0.8,1.0,2.0,7.0\},
    \label{eq:supp-bank-five}
\end{equation}
and for the remaining sampling budgets we set \(K=8\) with
\begin{equation}
    \{\rho_k\}_{k=1}^{8}
    =
    \{0.1,0.5,0.8,1.0,3.0,5.0,7.0,10.0\}.
    \label{eq:supp-bank-eight}
\end{equation}
Both banks contain exponents below and above one, which covers schedules that keep most steps at high noise levels as well as schedules that concentrate them near the end of the trajectory. The banks are kept fixed across datasets, solvers, and forward operators.

Two considerations determine the size of the bank. The derivation of Appendix~\ref{sec:supp-metric} requires \(\mathbf{T}\) to have full column rank, which holds when \(K\le N\). Beyond that, a larger bank increases the flexibility of the parameterization but also worsens the conditioning of \(\mathbf{T}\): Along its near-null directions a large change of the mixture weights induces only a small change of the predicted schedule, hence the diversity regularizer, which acts on the weights, translates less directly into a change of the schedule. Table~\ref{tab:supp-conditioning} lists the condition number \(\kappa(\mathbf{T})\) of the two banks above and, for reference, of denser banks obtained by placing \(K\) equally spaced exponents in \([0.1,10]\). The condition number grows by several orders of magnitude as \(K\) approaches \(N\). We therefore keep \(K=8\) for all budgets with \(N>8\). In preliminary experiments we did not observe a strong sensitivity of reconstruction quality to the exact choice of exponents, and we did not tune the bank per dataset, solver, or forward operator.

\begin{table}[t]
    \centering
    \caption{Condition number \(\kappa(\mathbf{T})\) of the template bank. The upper block reports the two banks used in all experiments, and the lower block reports denser banks with \(K\) equally spaced exponents in \([0.1,10]\) at \(N=15\).}
    \label{tab:supp-conditioning}
    \small
    \begin{tabular}{@{}llc@{}}
        \toprule
        \(N\) & Bank & \(\kappa(\mathbf{T})\) \\
        \midrule
        5  & \(K=5\), Eq.~\eqref{eq:supp-bank-five}  & \(8.2\times10^{3}\) \\
        8  & \(K=8\), Eq.~\eqref{eq:supp-bank-eight} & \(4.8\times10^{5}\) \\
        10 & \(K=8\), Eq.~\eqref{eq:supp-bank-eight} & \(1.5\times10^{5}\) \\
        15 & \(K=8\), Eq.~\eqref{eq:supp-bank-eight} & \(5.2\times10^{4}\) \\
        \midrule
        15 & \(K=8\), equally spaced  & \(1.4\times10^{5}\) \\
        15 & \(K=10\), equally spaced & \(8.9\times10^{6}\) \\
        15 & \(K=12\), equally spaced & \(1.3\times10^{9}\) \\
        15 & \(K=15\), equally spaced & \(2.9\times10^{13}\) \\
        \bottomrule
    \end{tabular}
\end{table}

\subsection{Inference Procedure}
\label{sec:supp-inference}

Let \(\mathcal{D}_{\theta}\) denote the frozen denoiser, \(\mathcal{C}\) the corrector of the inverse solver, and \(\psi\) its transition operator, as in Eqs.~\eqref{eq:denoiser}--\eqref{eq:noiser}. Inference starts from \(t_0=1\) and \(\x_{t_0}\sim\mathcal{N}(\bm 0,\I_d)\), which is the same initial state as the underlying solver, since every template satisfies \(\widetilde t_0^{(k)}=1\) and the predicted schedule therefore also starts at \(t_0=1\). At each step \(i=0,\ldots,N-1\), the solver computes
\begin{equation}
    \x_{0\mid t_i}
    =
    \mathcal{D}_{\theta}(\x_{t_i},t_i),
    \qquad
    \hat{\x}_{0\mid t_i}
    =
    \mathcal{C}(\x_{0\mid t_i},\A,\y),
    \label{eq:supp-inference-correction}
\end{equation}
and then transitions to the next noisy state,
\begin{equation}
    \x_{t_{i+1}}
    =
    \psi(\hat{\x}_{0\mid t_i},t_{i+1}).
    \label{eq:supp-inference-transition}
\end{equation}
Only at \(i=0\), and only once per reconstruction, LIST evaluates the predictor and forms the schedule that is used by all subsequent transitions,
\begin{equation}
    \mathbf{p}
    =
    \mathrm{softmax}
    \left(
        \Phi_{\zeta}
        \left(
            \x_{0\mid t_0},
            \hat{\x}_{0\mid t_0}
        \right)
    \right),
    \qquad
    \mathbf{t}
    =
    \mathbf{T}\mathbf{p}.
    \label{eq:supp-inference-schedule}
\end{equation}
After \(N\) reverse steps, the solver returns \(\x_{t_N}\). Algorithm~\ref{alg:supp-inference} summarizes the procedure, which differs from the underlying solver only in the two lines that predict the schedule.

\begin{algorithm}[t]
    \caption{Inference}
    \label{alg:supp-inference}
    \begin{algorithmic}[1]
        \Require Denoiser $\mathcal{D}_{\theta}$, corrector $\mathcal{C}$, transition operator $\psi$, sampling budget $N$, template bank $\mathbf{T}$, predictor $\Phi_\zeta$, operator $\A$, measurement $\y$
        \State $t_0 \gets 1$, sample $\x_{t_0} \sim \mathcal{N}(\bm 0, \I_d)$
        \For {$i \gets 0$ to $N-1$}
            \State $\x_{0\mid t_{i}} \gets \mathcal{D}_\theta(\x_{t_i},t_i)$
            \State $\hat{\x}_{0\mid t_{i}} \gets \mathcal{C}(\x_{0\mid t_i}, \A, \y)$
            \If {$i=0$}
                \State $\mathbf{p} \gets \mathrm{softmax}\!\left(\Phi_\zeta\!\left(\x_{0\mid t_0}, \hat{\x}_{0\mid t_0}\right)\right)$
                \State $\mathbf{t} \gets \mathbf{T}\mathbf{p}$
            \EndIf
            \State $\x_{t_{i+1}} \gets \psi(\hat{\x}_{0\mid t_i},t_{i+1})$
        \EndFor
        \State \Return $\x_{t_N}$
    \end{algorithmic}
\end{algorithm}

\subsection{Derivation of the Induced Metric}
\label{sec:supp-metric}

This subsection derives Eq.~\eqref{eq:induced-metric}.
The exponents \(\rho_1,\ldots,\rho_K\) are distinct and positive, and the last row of \(\mathbf{T}\) vanishes because \(\widetilde t_N^{(k)}=0\) for every \(k\). After removing that row, the remaining \(N\times K\) matrix has entries \(x_i^{\rho_k}\) with the \(N\) distinct positive nodes \(x_i=1-i/N\), \(i=0,\ldots,N-1\). This is a generalized Vandermonde matrix, and the functions \(x^{\rho_1},\ldots,x^{\rho_K}\) form a Chebyshev system on the positive real line, and therefore any \(K\) of its rows form an invertible submatrix. Hence \(\mathbf{T}\) has full column rank whenever \(K\le N\), which is the case for all banks used in this work.

Let \(\mathbf{T}^{+}\) denote the Moore--Penrose pseudoinverse of \(\mathbf{T}\). Full column rank gives \(\mathbf{T}^{+}\mathbf{T}=\I_K\). For a minibatch of size \(B\), let \(\mathbf{p}^{(b)}\) denote the weights predicted for the \(b\)-th sample, let \(\mathbf{t}^{(b)}=\mathbf{T}\mathbf{p}^{(b)}\) denote the corresponding schedule, and define
\begin{equation}
    \bar{\mathbf{p}}
    =
    \frac{1}{B}\sum_{b=1}^{B}\mathbf{p}^{(b)},
    \qquad
    \bar{\mathbf{t}}
    =
    \frac{1}{B}\sum_{b=1}^{B}\mathbf{t}^{(b)}
    =
    \mathbf{T}\bar{\mathbf{p}},
    \label{eq:supp-batch-means}
\end{equation}
where the last identity holds because Eq.~\eqref{eq:supp-template-bank} is linear in the weights. Writing \(\Delta\mathbf{p}=\mathbf{p}^{(b)}-\bar{\mathbf{p}}\) and \(\Delta\mathbf{t}=\mathbf{t}^{(b)}-\bar{\mathbf{t}}\), we obtain
\begin{equation}
    \Delta\mathbf{t}
    =
    \mathbf{T}\Delta\mathbf{p},
    \qquad
    \Delta\mathbf{p}
    =
    \mathbf{T}^{+}\mathbf{T}\Delta\mathbf{p}
    =
    \mathbf{T}^{+}\Delta\mathbf{t},
    \label{eq:supp-differences}
\end{equation}
and therefore
\begin{align}
    \left\|
        \mathbf{p}^{(b)}-\bar{\mathbf{p}}
    \right\|_2^2
    &=
    \left\|
        \mathbf{T}^{+}
        \left(
            \mathbf{t}^{(b)}-\bar{\mathbf{t}}
        \right)
    \right\|_2^2
    \nonumber\\
    &=
    \left(
        \mathbf{t}^{(b)}-\bar{\mathbf{t}}
    \right)^{\!\top}
    \mathbf{M}
    \left(
        \mathbf{t}^{(b)}-\bar{\mathbf{t}}
    \right),
    \label{eq:supp-induced-metric}
\end{align}
with
\begin{equation}
    \mathbf{M}
    =
    (\mathbf{T}^{+})^{\top}\mathbf{T}^{+},
    \label{eq:supp-metric-matrix}
\end{equation}
which is Eq.~\eqref{eq:induced-metric}. Averaging Eq.~\eqref{eq:supp-induced-metric} over the minibatch shows that the quantity inside the logarithm of the diversity regularizer of Eq.~\eqref{eq:diversity-regularization} is, up to the constant \(\delta\), the variance of the predicted schedules measured under \(\mathbf{M}\), and the regularizer is thus the negative logarithm of that variance.

The metric admits a compact form. If \(\mathbf{T}=\mathbf{U}\bm{\Sigma}\mathbf{V}^{\top}\) is a compact singular value decomposition, then \(\mathbf{T}^{+}=\mathbf{V}\bm{\Sigma}^{-1}\mathbf{U}^{\top}\) and \(\mathbf{M}=\mathbf{U}\bm{\Sigma}^{-2}\mathbf{U}^{\top}\). Consequently \(\mathbf{M}\) vanishes on the orthogonal complement of the column space of \(\mathbf{T}\), that is, on the schedule displacements that cannot be produced by any change of the mixture weights, and it weights the remaining directions by the inverse squared singular values. The Euclidean alternative \(\mathbf{M}=\I\) behaves differently: It is separable across indices and is therefore increased as much by uncoordinated displacements of individual timesteps as by a change of the allocation, and it is dominated by the coordinates near the start of the trajectory, whose magnitudes are orders of magnitude larger than those near the end.

For completeness, when \(K>N\) the matrix \(\mathbf{T}^{+}\mathbf{T}\) is an orthogonal projection rather than the identity, and the same argument gives
\begin{equation}
    \left\|\Delta\mathbf{p}\right\|_2^2
    =
    \Delta\mathbf{t}^{\top}\mathbf{M}\Delta\mathbf{t}
    +
    \left\|
        (\I-\mathbf{T}^{+}\mathbf{T})\Delta\mathbf{p}
    \right\|_2^2,
    \label{eq:supp-metric-general}
\end{equation}
whose second term collects the differences in weights that leave the predicted schedule unchanged. All experiments in this work satisfy \(K\le N\), hence this term is absent.

\section{Implementation Details}
\label{sec:supp-implementation}

\subsection{Data and Forward Operators}
\label{sec:supp-data}

For each dataset we use 2,000 images sampled from the training split and 100 disjoint images from the evaluation split. FFHQ~\cite{karras2019ffhq} and ImageNet~\cite{deng2009imagenet} images are resized to \(256\times256\) and normalized to \([0,1]\), without further preprocessing. Measurements follow Eq.~\eqref{eq:measurement},
\begin{equation}
    \y
    =
    \A\x^{*}
    +
    \sigma_{\mathrm{y}}\bepsilon_{\mathrm{y}},
    \qquad
    \bepsilon_{\mathrm{y}}
    \sim
    \mathcal{N}(\bm 0,\I_m),
    \qquad
    \sigma_{\mathrm{y}}=0.05,
    \label{eq:supp-measurement}
\end{equation}
where \(\sigma_{\mathrm{y}}=0.05\) refers to images represented in \([0,1]\) and corresponds to a standard deviation of \(0.1\) for the \([-1,1]\) representation used internally by the diffusion models.

The four forward operators are the following.
For \(4\times\) super-resolution, \(\A\) maps a \(256\times256\) image to \(64\times64\). The measurement is generated by antialiased cubic resampling with scale \(1/4\), kernel width 4, and symmetric reflection padding, and the data-consistency operations of the solvers use the corresponding bicubic kernel.
Gaussian deblurring uses a circular convolution with a normalized isotropic \(61\times61\) Gaussian kernel of standard deviation \(3.0\).
Motion deblurring uses a circular convolution with a randomly generated \(61\times61\) motion kernel with intensity parameter \(0.5\), and a separate kernel is drawn for each image, using a fresh random draw for each training sample and the fixed evaluation seed for each evaluation image.
Random inpainting removes 50 percent of the spatial positions, with one binary mask shared by the three color channels, such that each \(256\times256\) image has 32,768 missing spatial positions.
The evaluation images, their measurement noise, and the operator instances used at evaluation time are generated from seed 2026 and are identical for all scheduling strategies.

\subsection{Solvers and Pretrained Priors}
\label{sec:supp-solvers}

Within a dataset, all solvers and all scheduling strategies use the same frozen pretrained unconditional diffusion model at \(256\times256\) resolution, and no component of the solvers is retrained. We use the same pretrained priors as DiffPIR~\cite{zhu2023denoising}, namely the unconditional ImageNet model of guided diffusion~\cite{dhariwal2021guided} for ImageNet and the unconditional FFHQ model released with ILVR~\cite{choi2021ilvr} for FFHQ, and their sizes are listed in Table~\ref{tab:supp-parameters}. The number of NFEs reported in this paper equals the number of reverse steps \(N\), that is, one evaluation of \(\mathcal{D}_{\theta}\) per step, for all four solvers and all scheduling strategies.

Solver parameters follow the values recommended by the corresponding papers and are shared by all scheduling strategies.
DiffPIR~\cite{zhu2023denoising} uses \(\lambda=8\) and \(\zeta_{\mathrm{DiffPIR}}=1.0\), where \(\zeta_{\mathrm{DiffPIR}}\) denotes the parameter written as \(\zeta\) in the original DiffPIR paper and is unrelated to the predictor parameters \(\zeta\) used in this work.
DDNM~\cite{wang2023ddnm} uses the SVD-based DDNM+ implementation with the DDIM parameter \(\eta=0.85\)~\cite{song2021ddim}.
DDRM~\cite{kawar2022ddrm} uses \(\eta=0.85\) and \(\eta_{\mathrm{b}}=1\).
The measurement noise level supplied to DDNM+ and DDRM is \(\sigma_{\mathrm{y}}=0.05\), and the remaining options of both solvers follow their official defaults.

DAPS~\cite{zhang2025improving} performs 100 Langevin Markov chain Monte Carlo updates at each noise level. These updates use the current clean-image estimate and the forward operator only, and do not evaluate the diffusion model. Backpropagating through the 100 updates is expensive and numerically delicate, hence during training we replace the corrector by the straight-through form
\begin{equation}
    \hat{\x}_{0\mid t_i}
    =
    \x_{0\mid t_i}
    +
    \operatorname{stopgrad}
    \left(
        \mathcal{C}
        \left(
            \x_{0\mid t_i},
            \A,
            \y
        \right)
        -
        \x_{0\mid t_i}
    \right),
    \label{eq:supp-stop-gradient-corrector}
\end{equation}
which keeps the corrected value in the forward pass and treats \(\mathcal{C}\) as the identity in the backward pass. This yields an approximate gradient for the timestep predictor. The substitution is used only when training the predictor for DAPS, whereas the other three solvers are differentiated through their correctors, and inference always uses the exact corrector of the solver.

\subsection{Training}
\label{sec:supp-training}

For each dataset, a separate predictor is trained for each solver and each sampling budget, while a single predictor is shared across the four forward operators, as described in the main text. Training minimizes the objective of Eq.~\eqref{eq:training-objective},
\begin{equation}
    \mathcal{L}
    =
    \frac{1}{B}
    \sum_{b=1}^{B}
    \mathcal{L}_{\mathrm{rec}}^{(b)}
    +
    \lambda_{\mathrm{div}}
    \mathcal{L}_{\mathrm{div}},
    \label{eq:supp-training-objective}
\end{equation}
where \(\mathcal{L}_{\mathrm{rec}}^{(b)}\) is Eq.~\eqref{eq:supp-reconstruction-loss} evaluated on the \(b\)-th sample with its predicted schedule and \(\mathcal{L}_{\mathrm{div}}\) is the diversity regularizer of Eq.~\eqref{eq:diversity-regularization}. We use \(B=8\), \(\omega=1.0\), \(\lambda_{\mathrm{div}}=0.01\), and \(\delta=10^{-4}\) for the constant inside the logarithm of \(\mathcal{L}_{\mathrm{div}}\). Each training sample draws a forward operator from the four operators of Appendix~\ref{sec:supp-data}, a fresh measurement noise realization, and a fresh initial noisy state.

The predictor is optimized for 5,000 steps with AdamW, using a learning rate of \(10^{-4}\), a weight decay of \(10^{-4}\), and the PyTorch defaults for the remaining options. The global gradient norm is clipped to 1.0 and no learning rate schedule is used. Activation checkpointing is enabled. We use the final training iterate and do not perform validation-based checkpoint selection. The training seed is 2026 and training is run on four NVIDIA RTX 4090 GPUs. The template banks are given by Eqs.~\eqref{eq:supp-bank-five} and~\eqref{eq:supp-bank-eight}.

\subsection{Evaluation Protocol}
\label{sec:supp-evaluation}

For every quantitative comparison, the default schedule, LLE~\cite{zhang2025lle}, and LIST use the same evaluation images, measurements, initial noisy states, and solver randomness, such that the schedule is the only quantity that differs.

PSNR~\cite{hore2010image} and LPIPS~\cite{zhang2018lpips} are computed for each reconstruction, and we report their mean and standard deviation over the 100 evaluation images. PSNR is computed on images in \([0,1]\). LPIPS uses the AlexNet backbone, with inputs mapped from \([0,1]\) to \([-1,1]\).

FID~\cite{heusel2017fid} is computed from the 2,048-dimensional features of the pretrained Inception-v3 network. Each value compares the 100 reconstructions of a setting with their 100 reference images. A sample of this size is far below the size normally used for FID, hence the absolute values are strongly biased and should not be compared with FID values computed from larger sets. We report FID only as an auxiliary distribution-level statistic for comparing scheduling strategies under an otherwise identical protocol, and never use it for model or checkpoint selection. The paired PSNR and LPIPS results remain the primary reconstruction metrics.

\subsection{Ablation Variants}
\label{sec:supp-ablation-variants}

The variants of Table~\ref{tab:list-ablation} are trained with the same data, solver, sampling budget, optimizer settings, and number of steps as LIST, and differ only in how the schedule is produced.
Global timestep replaces the predictor by a single free vector \(\mathbf{o}\in\mathbb{R}^{N}\), shared by all instances and mapped to a schedule by Eqs.~\eqref{eq:supp-interval-widths} and~\eqref{eq:supp-oracle-schedule}.
Global mixture replaces the predictor by a single free vector of \(K\) logits, shared by all instances and mapped to a schedule by Eq.~\eqref{eq:supp-template-bank}.
Since neither variant depends on the instance, schedule exchange leaves their reconstructions unchanged and no \(\Delta\mathrm{PSNR}\) is reported for them.
Direct regression is the baseline of Appendix~\ref{sec:supp-direct}. Because it has no mixture weights, its diversity-regularized version applies the penalty of Eq.~\eqref{eq:diversity-regularization} to the predicted schedules \(\mathbf{t}^{(b)}\) instead, that is, in the Euclidean geometry of the timestep space.
LIST w/o Div. sets \(\lambda_{\mathrm{div}}=0\) and is otherwise identical to LIST.
The Oracle row uses the procedure of Appendix~\ref{sec:supp-oracle} and requires the ground-truth image, and it is therefore an analytical reference rather than a competing method.

\section{Additional Experimental Results}
\label{sec:supp-results}

\subsection{Additional Quantitative Results}
\label{sec:supp-extended-paired}

Tables~\ref{tab:supp-ffhq-extended} and~\ref{tab:supp-imagenet-extended} report PSNR and LPIPS at 10 and 15 NFEs, complementing the 5 and 8 NFE results of Tables~\ref{tab:ffhq-results} and~\ref{tab:imagenet-results}. Each entry is the mean and standard deviation over the same 100 evaluation images, and the best value among the default schedule, LLE, and LIST is shown in bold within each solver and task.

The two tables cover 64 combinations of dataset, solver, forward operator, and sampling budget. LIST improves LPIPS over the default schedule in all 64 combinations and PSNR in 63 of them, the single exception being motion deblurring with DiffPIR on ImageNet at 15 NFEs. Compared with LLE, LIST attains better LPIPS in 61 combinations and better PSNR in 59. The remaining cases are concentrated on DAPS on FFHQ and on motion deblurring on ImageNet. The margins at these larger budgets are smaller than at 5 and 8 NFEs. Averaged over the 32 combinations of dataset, solver, and forward operator available at each budget, the PSNR improvement of LIST over the default schedule is 1.55, 1.15, 0.81, and 0.53 dB at 5, 8, 10, and 15 NFEs, and the corresponding LPIPS improvement is 0.060, 0.058, 0.045, and 0.039. This is the expected behaviour: As the trajectory becomes less compressed, the choice of the schedule matters less, and the room left for instance-specific allocation shrinks accordingly.

The predictor is trained with 50\% random inpainting. Applied without retraining to unseen inpainting ratios of 40\% and 60\% with DiffPIR at 8 NFEs on FFHQ, LIST improves PSNR over the default schedule by 0.78 and 0.47 dB, respectively. Since LIST makes no assumption on the forward operator beyond those of the underlying solver, it also applies to nonlinear inverse problems. For high dynamic range (HDR) reconstruction with DAPS at 8 NFEs on FFHQ, a predictor retrained for this task improves PSNR from 23.14 dB with the default schedule to 23.92 dB. Each of these checks covers a single setting: The inpainting results suggest that the predictor transfers to operator settings unseen during training, and the HDR result suggests that LIST is not restricted to linear forward operators, but neither is as extensive as the evaluations above.

\begin{table*}[t]
    \centering
    \caption{Results on FFHQ at 10 and 15 NFEs. Each entry reports the mean and standard deviation over the 100 evaluation images, and the best result within each solver and task is \textbf{bold}.}
    \label{tab:supp-ffhq-extended}
    \begingroup
    \setlength{\tabcolsep}{4.2pt}
    \renewcommand{\arraystretch}{1.04}
    \small
    \begin{tabular}{lllcccc}
        \toprule
        \multirow{2}{*}{NFE}
        & \multirow{2}{*}{Solver}
        & \multirow{2}{*}{Method}
        & \multicolumn{4}{c}{PSNR\(\uparrow\) / LPIPS\(\downarrow\)} \\
        \cmidrule(lr){4-7}
        & & & \shortstack{\(4\times\) super\\resolution} & \shortstack{Gaussian\\deblurring} & \shortstack{motion\\deblurring} & \shortstack{random\\inpainting} \\
        \midrule
        \multirow{12}{*}{10} & \multirow{3}{*}{DiffPIR} & Default & \ms{26.42}{1.52}/\ms{0.308}{0.036} & \ms{24.66}{3.58}/\ms{0.362}{0.094} & \ms{25.11}{1.69}/\ms{0.356}{0.043} & \ms{27.33}{0.64}/\ms{0.323}{0.033} \\
         &  & LLE & \ms{26.64}{1.62}/\ms{0.288}{0.033} & \ms{25.67}{2.31}/\ms{0.336}{0.050} & \ms{25.34}{2.44}/\ms{0.341}{0.042} & \ms{27.34}{0.63}/\ms{0.321}{0.033} \\
         &  & LIST & \bms{26.72}{1.62}/\bms{0.285}{0.039} & \bms{26.00}{2.36}/\bms{0.332}{0.078} & \bms{25.66}{1.95}/\bms{0.316}{0.056} & \bms{27.78}{0.62}/\bms{0.286}{0.046} \\
        \cmidrule(lr){2-7}
         & \multirow{3}{*}{DAPS} & Default & \ms{24.20}{0.73}/\ms{0.415}{0.071} & \ms{23.97}{1.56}/\ms{0.352}{0.070} & \ms{24.02}{1.01}/\ms{0.360}{0.069} & \ms{25.69}{0.75}/\ms{0.275}{0.053} \\
         &  & LLE & \bms{24.71}{1.13}/\ms{0.443}{0.059} & \ms{23.87}{1.65}/\ms{0.609}{0.064} & \bms{24.81}{1.55}/\ms{0.302}{0.058} & \ms{25.73}{0.73}/\ms{0.268}{0.052} \\
         &  & LIST & \ms{24.68}{0.81}/\bms{0.357}{0.068} & \bms{24.32}{1.64}/\bms{0.320}{0.071} & \ms{24.64}{1.03}/\bms{0.299}{0.071} & \bms{26.00}{1.12}/\bms{0.221}{0.058} \\
        \cmidrule(lr){2-7}
         & \multirow{3}{*}{DDNM} & Default & \ms{23.70}{0.63}/\ms{0.590}{0.080} & \ms{25.70}{2.30}/\ms{0.244}{0.063} & \ms{27.81}{2.17}/\ms{0.191}{0.048} & \ms{27.50}{1.56}/\ms{0.136}{0.028} \\
         &  & LLE & \ms{24.88}{0.92}/\ms{0.498}{0.078} & \ms{25.63}{2.32}/\ms{0.240}{0.059} & \ms{27.82}{2.17}/\ms{0.178}{0.047} & \ms{28.01}{1.58}/\ms{0.139}{0.029} \\
         &  & LIST & \bms{24.94}{0.85}/\bms{0.482}{0.079} & \bms{25.82}{2.33}/\bms{0.237}{0.067} & \bms{27.92}{2.44}/\bms{0.172}{0.065} & \bms{29.98}{1.76}/\bms{0.067}{0.021} \\
        \cmidrule(lr){2-7}
         & \multirow{3}{*}{DDRM} & Default & \ms{27.55}{1.74}/\ms{0.198}{0.041} & \ms{25.50}{2.29}/\ms{0.246}{0.067} & \ms{28.06}{2.19}/\ms{0.185}{0.052} & \ms{27.47}{1.59}/\ms{0.140}{0.029} \\
         &  & LLE & \ms{27.73}{1.70}/\ms{0.256}{0.045} & \ms{25.61}{2.27}/\ms{0.262}{0.084} & \ms{28.29}{2.19}/\ms{0.167}{0.052} & \ms{28.71}{1.51}/\ms{0.120}{0.027} \\
         &  & LIST & \bms{27.94}{1.81}/\bms{0.183}{0.042} & \bms{25.78}{2.37}/\bms{0.233}{0.070} & \bms{28.57}{2.38}/\bms{0.165}{0.051} & \bms{29.10}{2.09}/\bms{0.112}{0.031} \\
        \midrule
        \multirow{12}{*}{15} & \multirow{3}{*}{DiffPIR} & Default & \ms{26.48}{1.55}/\ms{0.292}{0.035} & \ms{25.87}{2.35}/\ms{0.346}{0.060} & \ms{27.16}{2.05}/\ms{0.273}{0.035} & \ms{27.58}{0.58}/\ms{0.310}{0.034} \\
         &  & LLE & \bms{26.77}{1.66}/\ms{0.289}{0.032} & \ms{25.82}{2.36}/\ms{0.330}{0.053} & \ms{26.47}{2.66}/\ms{0.278}{0.050} & \ms{27.56}{0.58}/\ms{0.309}{0.034} \\
         &  & LIST & \ms{26.66}{1.63}/\bms{0.277}{0.039} & \bms{26.23}{2.31}/\bms{0.321}{0.078} & \bms{27.32}{2.33}/\bms{0.255}{0.047} & \bms{27.90}{0.54}/\bms{0.284}{0.046} \\
        \cmidrule(lr){2-7}
         & \multirow{3}{*}{DAPS} & Default & \ms{24.61}{0.79}/\ms{0.404}{0.071} & \ms{24.31}{1.69}/\ms{0.322}{0.069} & \ms{24.97}{1.17}/\ms{0.298}{0.063} & \ms{26.55}{0.65}/\ms{0.229}{0.052} \\
         &  & LLE & \ms{25.11}{1.18}/\ms{0.439}{0.057} & \ms{24.11}{1.73}/\ms{0.575}{0.065} & \ms{24.76}{2.00}/\ms{0.278}{0.057} & \bms{26.75}{0.64}/\ms{0.248}{0.051} \\
         &  & LIST & \bms{25.59}{0.96}/\bms{0.297}{0.060} & \bms{24.86}{1.78}/\bms{0.282}{0.069} & \bms{25.74}{1.18}/\bms{0.242}{0.059} & \ms{26.69}{1.03}/\bms{0.188}{0.055} \\
        \cmidrule(lr){2-7}
         & \multirow{3}{*}{DDNM} & Default & \ms{23.42}{0.60}/\ms{0.604}{0.081} & \ms{25.77}{2.35}/\ms{0.234}{0.067} & \ms{28.02}{2.24}/\ms{0.181}{0.048} & \ms{29.24}{1.64}/\ms{0.105}{0.024} \\
         &  & LLE & \ms{24.77}{0.92}/\ms{0.490}{0.080} & \ms{25.74}{2.35}/\ms{0.226}{0.064} & \ms{28.02}{2.23}/\ms{0.169}{0.048} & \ms{29.46}{1.64}/\ms{0.108}{0.025} \\
         &  & LIST & \bms{24.93}{0.84}/\bms{0.477}{0.078} & \bms{25.84}{2.35}/\bms{0.222}{0.070} & \bms{28.99}{2.56}/\bms{0.154}{0.073} & \bms{30.75}{1.70}/\bms{0.055}{0.014} \\
        \cmidrule(lr){2-7}
         & \multirow{3}{*}{DDRM} & Default & \ms{27.95}{1.79}/\ms{0.182}{0.043} & \ms{25.73}{2.37}/\ms{0.228}{0.064} & \ms{28.53}{2.27}/\ms{0.170}{0.052} & \ms{29.20}{1.68}/\ms{0.110}{0.025} \\
         &  & LLE & \ms{28.11}{1.76}/\ms{0.222}{0.046} & \ms{25.87}{2.31}/\ms{0.272}{0.084} & \ms{28.54}{2.26}/\ms{0.160}{0.052} & \ms{29.72}{1.69}/\ms{0.090}{0.022} \\
         &  & LIST & \bms{28.16}{1.80}/\bms{0.177}{0.044} & \bms{25.96}{2.36}/\bms{0.226}{0.069} & \bms{28.63}{2.35}/\bms{0.147}{0.051} & \bms{30.22}{2.09}/\bms{0.085}{0.021} \\
        \bottomrule
    \end{tabular}
    \endgroup
\end{table*}

\begin{table*}[t]
    \centering
    \caption{Results on ImageNet at 10 and 15 NFEs. Each entry reports the mean and standard deviation over the 100 evaluation images, and the best result within each solver and task is \textbf{bold}.}
    \label{tab:supp-imagenet-extended}
    \begingroup
    \setlength{\tabcolsep}{4.2pt}
    \renewcommand{\arraystretch}{1.04}
    \small
    \begin{tabular}{lllcccc}
        \toprule
        \multirow{2}{*}{NFE}
        & \multirow{2}{*}{Solver}
        & \multirow{2}{*}{Method}
        & \multicolumn{4}{c}{PSNR\(\uparrow\) / LPIPS\(\downarrow\)} \\
        \cmidrule(lr){4-7}
        & & & \shortstack{\(4\times\) super\\resolution} & \shortstack{Gaussian\\deblurring} & \shortstack{motion\\deblurring} & \shortstack{random\\inpainting} \\
        \midrule
        \multirow{12}{*}{10} & \multirow{3}{*}{DiffPIR} & Default & \ms{23.54}{2.82}/\ms{0.422}{0.064} & \ms{17.47}{2.21}/\ms{0.626}{0.092} & \ms{21.68}{2.45}/\ms{0.496}{0.082} & \ms{25.10}{1.89}/\ms{0.315}{0.058} \\
         &  & LLE & \ms{23.33}{2.84}/\ms{0.414}{0.071} & \ms{21.84}{2.69}/\bms{0.513}{0.092} & \bms{23.41}{3.10}/\bms{0.426}{0.100} & \ms{25.11}{1.89}/\ms{0.313}{0.058} \\
         &  & LIST & \bms{23.80}{2.91}/\bms{0.407}{0.075} & \bms{22.09}{2.70}/\bms{0.513}{0.103} & \ms{23.10}{2.52}/\ms{0.454}{0.076} & \bms{25.68}{1.88}/\bms{0.282}{0.060} \\
        \cmidrule(lr){2-7}
         & \multirow{3}{*}{DAPS} & Default & \ms{21.68}{1.80}/\ms{0.619}{0.110} & \ms{21.25}{2.52}/\ms{0.665}{0.135} & \ms{21.52}{1.95}/\ms{0.539}{0.111} & \ms{23.61}{1.78}/\ms{0.283}{0.096} \\
         &  & LLE & \ms{21.99}{2.19}/\ms{0.665}{0.114} & \ms{20.94}{2.57}/\ms{0.793}{0.127} & \ms{22.07}{2.58}/\ms{0.509}{0.124} & \ms{23.70}{1.76}/\ms{0.279}{0.096} \\
         &  & LIST & \bms{22.12}{1.97}/\bms{0.560}{0.114} & \bms{21.43}{2.47}/\bms{0.618}{0.119} & \bms{22.39}{2.06}/\bms{0.446}{0.107} & \bms{24.30}{1.86}/\bms{0.223}{0.120} \\
        \cmidrule(lr){2-7}
         & \multirow{3}{*}{DDNM} & Default & \ms{21.43}{1.71}/\ms{0.715}{0.120} & \ms{22.11}{2.79}/\ms{0.560}{0.178} & \ms{23.91}{3.20}/\ms{0.361}{0.132} & \ms{23.83}{2.63}/\ms{0.222}{0.079} \\
         &  & LLE & \ms{22.40}{2.15}/\ms{0.632}{0.132} & \ms{22.06}{2.80}/\ms{0.547}{0.177} & \ms{23.93}{3.21}/\ms{0.335}{0.129} & \ms{24.58}{2.85}/\ms{0.191}{0.071} \\
         &  & LIST & \bms{22.44}{2.14}/\bms{0.630}{0.133} & \bms{22.44}{2.72}/\bms{0.501}{0.165} & \bms{24.26}{3.46}/\bms{0.324}{0.139} & \bms{25.34}{3.02}/\bms{0.148}{0.062} \\
        \cmidrule(lr){2-7}
         & \multirow{3}{*}{DDRM} & Default & \ms{23.63}{2.98}/\ms{0.412}{0.134} & \ms{22.14}{2.80}/\ms{0.567}{0.182} & \ms{24.62}{3.18}/\ms{0.324}{0.154} & \ms{23.84}{2.65}/\ms{0.221}{0.080} \\
         &  & LLE & \ms{23.64}{2.93}/\ms{0.421}{0.132} & \ms{22.02}{2.73}/\ms{0.604}{0.178} & \ms{24.65}{3.14}/\bms{0.289}{0.142} & \ms{24.15}{2.29}/\ms{0.277}{0.120} \\
         &  & LIST & \bms{23.93}{3.04}/\bms{0.397}{0.134} & \bms{22.28}{2.78}/\bms{0.563}{0.184} & \bms{25.06}{3.31}/\ms{0.307}{0.162} & \bms{25.47}{3.04}/\bms{0.146}{0.064} \\
        \midrule
        \multirow{12}{*}{15} & \multirow{3}{*}{DiffPIR} & Default & \ms{23.66}{2.92}/\ms{0.407}{0.072} & \ms{21.40}{2.61}/\ms{0.528}{0.110} & \bms{24.17}{3.00}/\ms{0.401}{0.096} & \ms{25.46}{1.85}/\ms{0.297}{0.060} \\
         &  & LLE & \ms{23.36}{2.85}/\ms{0.411}{0.072} & \ms{21.83}{2.68}/\ms{0.514}{0.089} & \ms{23.47}{3.24}/\ms{0.421}{0.108} & \ms{25.47}{1.85}/\ms{0.297}{0.060} \\
         &  & LIST & \bms{24.19}{2.91}/\bms{0.357}{0.072} & \bms{22.11}{2.59}/\bms{0.512}{0.095} & \ms{23.99}{3.13}/\bms{0.392}{0.092} & \bms{25.97}{1.85}/\bms{0.255}{0.060} \\
        \cmidrule(lr){2-7}
         & \multirow{3}{*}{DAPS} & Default & \ms{21.83}{1.86}/\ms{0.626}{0.117} & \ms{21.42}{2.62}/\ms{0.649}{0.138} & \ms{21.95}{2.15}/\ms{0.513}{0.118} & \ms{24.43}{1.83}/\ms{0.229}{0.090} \\
         &  & LLE & \ms{22.10}{2.17}/\ms{0.605}{0.104} & \ms{20.94}{2.57}/\ms{0.792}{0.126} & \ms{21.94}{2.71}/\ms{0.519}{0.131} & \ms{24.45}{1.81}/\ms{0.231}{0.090} \\
         &  & LIST & \bms{22.50}{2.15}/\bms{0.539}{0.119} & \bms{21.64}{2.60}/\bms{0.598}{0.124} & \bms{22.99}{2.33}/\bms{0.410}{0.106} & \bms{24.54}{2.02}/\bms{0.200}{0.119} \\
        \cmidrule(lr){2-7}
         & \multirow{3}{*}{DDNM} & Default & \ms{21.47}{1.64}/\ms{0.711}{0.119} & \ms{22.17}{2.82}/\ms{0.556}{0.185} & \ms{24.08}{3.30}/\ms{0.350}{0.136} & \ms{24.98}{2.98}/\ms{0.176}{0.062} \\
         &  & LLE & \ms{22.21}{2.08}/\ms{0.639}{0.133} & \ms{22.14}{2.81}/\ms{0.542}{0.187} & \ms{24.10}{3.29}/\ms{0.333}{0.132} & \ms{25.23}{3.11}/\ms{0.174}{0.060} \\
         &  & LIST & \bms{22.32}{2.09}/\bms{0.636}{0.131} & \bms{23.09}{2.77}/\bms{0.520}{0.174} & \bms{24.49}{3.53}/\bms{0.321}{0.142} & \bms{25.37}{2.60}/\bms{0.165}{0.074} \\
        \cmidrule(lr){2-7}
         & \multirow{3}{*}{DDRM} & Default & \ms{23.85}{3.07}/\ms{0.400}{0.136} & \ms{22.17}{2.80}/\ms{0.546}{0.181} & \ms{24.90}{3.27}/\ms{0.314}{0.157} & \ms{25.09}{2.91}/\ms{0.164}{0.065} \\
         &  & LLE & \ms{23.72}{2.96}/\ms{0.413}{0.132} & \ms{22.04}{2.73}/\ms{0.584}{0.182} & \ms{24.88}{3.21}/\ms{0.306}{0.145} & \ms{24.94}{2.58}/\ms{0.216}{0.103} \\
         &  & LIST & \bms{24.12}{3.07}/\bms{0.389}{0.137} & \bms{22.22}{2.75}/\bms{0.534}{0.185} & \bms{25.24}{3.35}/\bms{0.287}{0.158} & \bms{26.24}{3.39}/\bms{0.118}{0.069} \\
        \bottomrule
    \end{tabular}
    \endgroup
\end{table*}

\subsection{FID}
\label{sec:supp-fid}

Table~\ref{tab:supp-fid} reports FID at all four sampling budgets, where SR, GD, MD, and RI denote \(4\times\) super-resolution, Gaussian deblurring, motion deblurring, and random inpainting. As stated in Appendix~\ref{sec:supp-evaluation}, each value is computed from 100 reconstructions, hence the absolute numbers are strongly biased and are meaningful only as a comparison between scheduling strategies evaluated on identical images, measurements, and initial noisy states.

Under this reading, LIST improves FID over the default schedule in all 128 reported combinations of dataset, solver, forward operator, and sampling budget, and attains the lowest FID of the three strategies in 119 of them. The nine remaining cases all occur at 10 or 15 NFEs, and eight of them on ImageNet, where LLE is occasionally better. LLE is worse than the default schedule in a number of settings, most visibly for DAPS Gaussian deblurring on FFHQ, whereas LIST is not.

\begin{table*}[t]
    \centering
    \caption{FID on FFHQ and ImageNet, computed between the 100 reconstructions and the 100 reference images of each setting. Lower is better and the best result within each solver and task is \textbf{bold}. Absolute values are biased by the small sample size and should be read only as a comparison between scheduling strategies.}
    \label{tab:supp-fid}
    \begingroup
    \setlength{\tabcolsep}{3.1pt}
    \renewcommand{\arraystretch}{0.86}
    \scriptsize
    \begin{tabular}{lllrrrrrrrr}
        \toprule
        \multirow{2}{*}{NFE}
        & \multirow{2}{*}{Solver}
        & \multirow{2}{*}{Method}
        & \multicolumn{4}{c}{FFHQ}
        & \multicolumn{4}{c}{ImageNet} \\
        \cmidrule(lr){4-7}
        \cmidrule(lr){8-11}
        & & & SR & GD & MD & RI & SR & GD & MD & RI \\
        \midrule
        \multirow{12}{*}{5} & \multirow{3}{*}{DiffPIR} & Default & 98.21 & 393.79 & 117.92 & 92.61 & 162.29 & 353.11 & 301.47 & 107.70 \\
         &  & LLE & 94.31 & 118.34 & 105.11 & 90.47 & 143.15 & 296.05 & 241.20 & 104.25 \\
         &  & LIST & \textbf{89.94} & \textbf{106.25} & \textbf{103.75} & \textbf{88.79} & \textbf{141.00} & \textbf{272.84} & \textbf{223.39} & \textbf{103.41} \\
        \cmidrule(lr){2-11}
         & \multirow{3}{*}{DAPS} & Default & 163.03 & 130.40 & 188.34 & 117.81 & 209.77 & 246.66 & 242.26 & 167.00 \\
         &  & LLE & 161.82 & 130.86 & 184.98 & 110.85 & 223.74 & 270.02 & 243.37 & 160.55 \\
         &  & LIST & \textbf{157.05} & \textbf{124.45} & \textbf{155.95} & \textbf{101.82} & \textbf{198.32} & \textbf{225.53} & \textbf{217.25} & \textbf{129.42} \\
        \cmidrule(lr){2-11}
         & \multirow{3}{*}{DDNM} & Default & 161.24 & 111.80 & 104.04 & 94.49 & 219.66 & 198.61 & 140.66 & 179.64 \\
         &  & LLE & 153.12 & 108.80 & 96.85 & 94.23 & 198.66 & 193.30 & 139.55 & 164.75 \\
         &  & LIST & \textbf{149.87} & \textbf{108.32} & \textbf{92.38} & \textbf{83.03} & \textbf{192.69} & \textbf{191.24} & \textbf{132.49} & \textbf{152.41} \\
        \cmidrule(lr){2-11}
         & \multirow{3}{*}{DDRM} & Default & 93.14 & 114.53 & 102.23 & 96.44 & 137.21 & 199.74 & 136.23 & 179.42 \\
         &  & LLE & 125.49 & 118.34 & 97.67 & 94.81 & 140.38 & 207.28 & 127.20 & 165.14 \\
         &  & LIST & \textbf{91.98} & \textbf{113.62} & \textbf{95.32} & \textbf{83.21} & \textbf{127.70} & \textbf{187.04} & \textbf{120.16} & \textbf{141.84} \\
        \midrule
        \multirow{12}{*}{8} & \multirow{3}{*}{DiffPIR} & Default & 85.09 & 199.36 & 121.93 & 76.10 & 146.18 & 329.47 & 248.86 & 79.39 \\
         &  & LLE & 82.37 & 98.76 & 96.46 & 71.22 & 139.06 & 198.06 & 196.44 & 77.74 \\
         &  & LIST & \textbf{77.37} & \textbf{97.50} & \textbf{89.72} & \textbf{68.32} & \textbf{133.02} & \textbf{188.15} & \textbf{191.46} & \textbf{68.45} \\
        \cmidrule(lr){2-11}
         & \multirow{3}{*}{DAPS} & Default & 149.04 & 117.61 & 158.55 & 97.66 & 205.17 & 235.24 & 222.25 & 116.81 \\
         &  & LLE & 155.49 & 201.40 & 149.89 & 90.15 & 222.34 & 261.98 & 226.14 & 118.46 \\
         &  & LIST & \textbf{140.64} & \textbf{110.73} & \textbf{138.53} & \textbf{81.56} & \textbf{185.89} & \textbf{214.32} & \textbf{187.03} & \textbf{77.81} \\
        \cmidrule(lr){2-11}
         & \multirow{3}{*}{DDNM} & Default & 158.70 & 109.64 & 101.07 & 80.24 & 216.83 & 193.66 & 134.95 & 134.80 \\
         &  & LLE & 149.68 & 108.54 & 91.21 & 83.63 & 184.01 & 187.83 & 126.18 & 113.81 \\
         &  & LIST & \textbf{146.81} & \textbf{105.12} & \textbf{88.76} & \textbf{63.97} & \textbf{178.11} & \textbf{182.41} & \textbf{119.49} & \textbf{106.68} \\
        \cmidrule(lr){2-11}
         & \multirow{3}{*}{DDRM} & Default & 92.74 & 111.71 & 97.33 & 84.10 & 131.44 & 195.64 & 116.77 & 138.02 \\
         &  & LLE & 106.27 & 117.79 & 86.61 & 80.35 & 130.41 & 199.94 & 107.20 & 119.76 \\
         &  & LIST & \textbf{87.67} & \textbf{104.84} & \textbf{85.26} & \textbf{74.73} & \textbf{125.03} & \textbf{183.03} & \textbf{103.76} & \textbf{99.84} \\
        \midrule
        \multirow{12}{*}{10} & \multirow{3}{*}{DiffPIR} & Default & 82.16 & 125.55 & 97.11 & 70.58 & 135.24 & 293.29 & 203.42 & 72.06 \\
         &  & LLE & 75.38 & 113.68 & 98.78 & 70.27 & \textbf{129.54} & \textbf{186.57} & \textbf{151.89} & 70.77 \\
         &  & LIST & \textbf{75.34} & \textbf{98.27} & \textbf{94.32} & \textbf{62.65} & 131.17 & 189.55 & 170.68 & \textbf{59.15} \\
        \cmidrule(lr){2-11}
         & \multirow{3}{*}{DAPS} & Default & 146.93 & 113.98 & 147.86 & 86.04 & 200.87 & 233.19 & 220.51 & 103.40 \\
         &  & LLE & 142.24 & 195.14 & 132.47 & 84.24 & 220.44 & 261.55 & 216.50 & 100.96 \\
         &  & LIST & \textbf{130.72} & \textbf{108.00} & \textbf{127.42} & \textbf{75.59} & \textbf{176.96} & \textbf{213.42} & \textbf{179.52} & \textbf{69.78} \\
        \cmidrule(lr){2-11}
         & \multirow{3}{*}{DDNM} & Default & 161.29 & 109.53 & 93.34 & 72.79 & 218.56 & 191.69 & 130.42 & 120.14 \\
         &  & LLE & 148.77 & 111.40 & 87.30 & 76.83 & \textbf{183.39} & 182.26 & \textbf{106.30} & 105.07 \\
         &  & LIST & \textbf{147.65} & \textbf{102.86} & \textbf{86.32} & \textbf{48.87} & 189.72 & \textbf{180.58} & 121.15 & \textbf{83.49} \\
        \cmidrule(lr){2-11}
         & \multirow{3}{*}{DDRM} & Default & 95.75 & 110.47 & 93.41 & 85.43 & 137.56 & 196.69 & 117.07 & 119.06 \\
         &  & LLE & 97.22 & 107.69 & \textbf{84.30} & 72.84 & 132.77 & 201.47 & \textbf{104.35} & 107.94 \\
         &  & LIST & \textbf{86.21} & \textbf{105.43} & 86.06 & \textbf{68.03} & \textbf{129.60} & \textbf{193.86} & 113.05 & \textbf{81.76} \\
        \midrule
        \multirow{12}{*}{15} & \multirow{3}{*}{DiffPIR} & Default & 76.57 & 106.51 & 67.57 & 67.07 & 131.10 & 223.88 & 141.44 & 65.06 \\
         &  & LLE & 76.24 & 99.27 & 74.06 & 65.75 & 126.80 & \textbf{183.51} & 155.23 & 65.06 \\
         &  & LIST & \textbf{68.29} & \textbf{97.85} & \textbf{64.32} & \textbf{59.13} & \textbf{114.47} & 194.60 & \textbf{125.64} & \textbf{54.26} \\
        \cmidrule(lr){2-11}
         & \multirow{3}{*}{DAPS} & Default & 144.14 & 107.50 & 130.13 & 74.26 & 195.99 & 229.41 & 215.44 & 81.39 \\
         &  & LLE & 143.90 & 179.48 & 125.44 & 75.71 & 202.89 & 264.26 & 225.66 & 85.31 \\
         &  & LIST & \textbf{119.56} & \textbf{100.43} & \textbf{112.29} & \textbf{67.37} & \textbf{167.42} & \textbf{205.32} & \textbf{167.11} & \textbf{63.36} \\
        \cmidrule(lr){2-11}
         & \multirow{3}{*}{DDNM} & Default & 166.73 & 104.55 & 93.24 & 65.25 & 225.39 & 194.66 & 127.77 & 92.94 \\
         &  & LLE & 149.66 & 99.27 & 78.28 & 66.82 & 190.11 & 185.38 & 118.66 & 86.16 \\
         &  & LIST & \textbf{148.24} & \textbf{98.42} & \textbf{76.24} & \textbf{41.48} & \textbf{189.91} & \textbf{182.60} & \textbf{112.84} & \textbf{78.32} \\
        \cmidrule(lr){2-11}
         & \multirow{3}{*}{DDRM} & Default & 90.17 & 106.97 & 89.61 & 68.53 & 129.79 & 188.34 & 118.33 & 92.67 \\
         &  & LLE & 86.29 & 104.42 & 78.94 & 57.54 & 126.71 & 197.30 & \textbf{106.72} & 90.90 \\
         &  & LIST & \textbf{84.12} & \textbf{97.18} & \textbf{77.32} & \textbf{53.53} & \textbf{112.49} & \textbf{183.27} & 111.09 & \textbf{62.18} \\
        \bottomrule
    \end{tabular}
    \endgroup
\end{table*}

\subsection{Sensitivity to the Loss Weight}
\label{sec:supp-omega}

\begin{figure*}[t]
    \centering
    \includegraphics[width=0.94\textwidth]{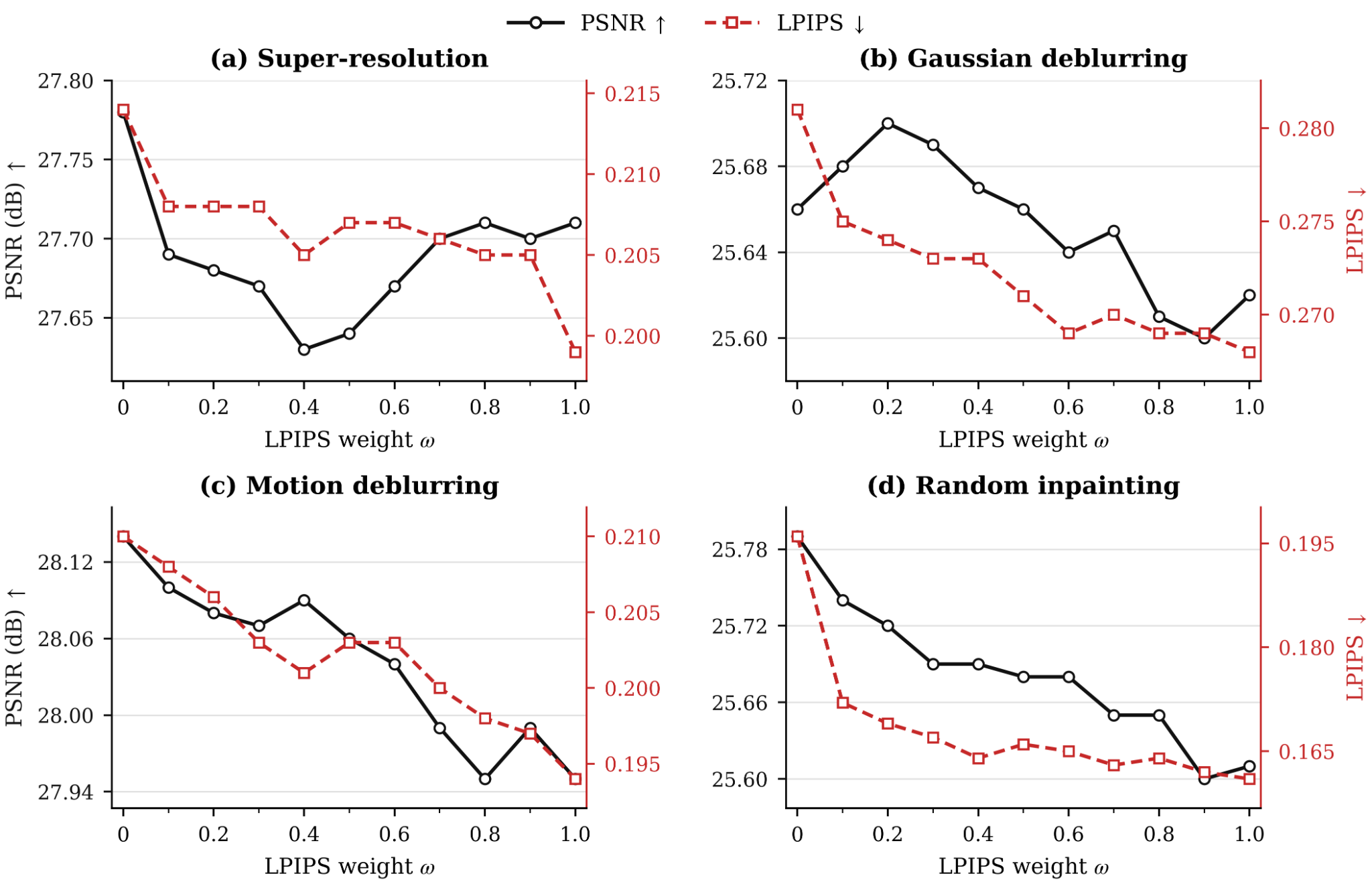}
    \caption{Sensitivity to the weight \(\omega\) of the perceptual term, evaluated on FFHQ with DDRM at 5 NFEs. PSNR and LPIPS are reported for the four inverse problems.}
    \label{fig:supp-omega}
\end{figure*}

Figure~\ref{fig:supp-omega} varies the weight \(\omega\) of the perceptual term in Eq.~\eqref{eq:supp-reconstruction-loss} on the four inverse problems, using DDRM at 5 NFEs on FFHQ, with all remaining settings as in Appendix~\ref{sec:supp-training}. Increasing \(\omega\) shifts the objective towards the perceptual term and generally reduces LPIPS, while its effect on PSNR depends on the forward operator. We use \(\omega=1.0\) in all other experiments and do not tune it per dataset, solver, or forward operator.

\subsection{Additional Qualitative Comparisons}
\label{sec:supp-qualitative}

\begin{figure*}[p]
    \centering
    \includegraphics[height=0.82\textheight,keepaspectratio]{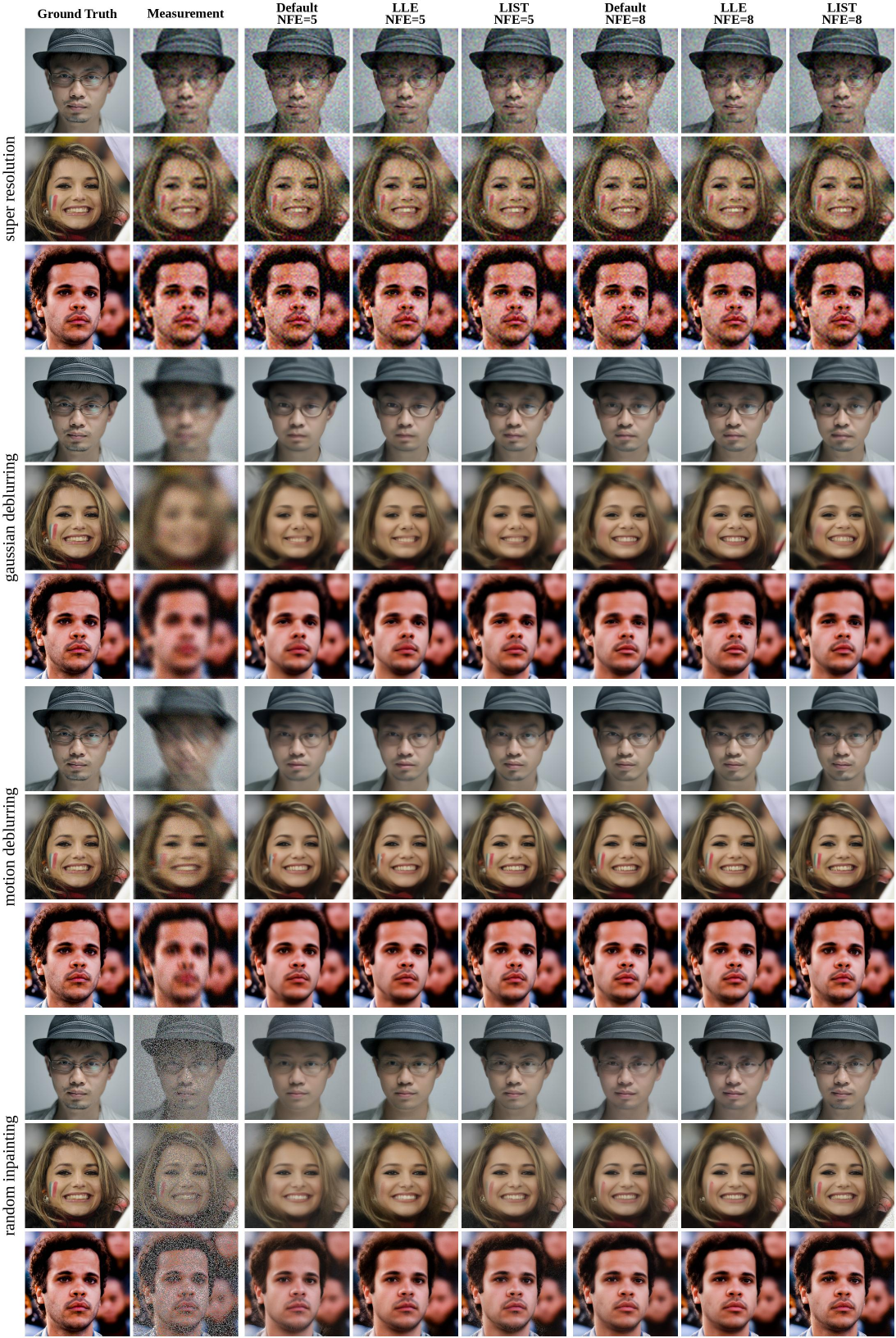}
    \caption{Qualitative comparisons on FFHQ with DDNM at 5 and 8 NFEs on the four inverse problems.}
    \label{fig:supp-qual-ffhq}
\end{figure*}

\begin{figure*}[p]
    \centering
    \includegraphics[height=0.82\textheight,keepaspectratio]{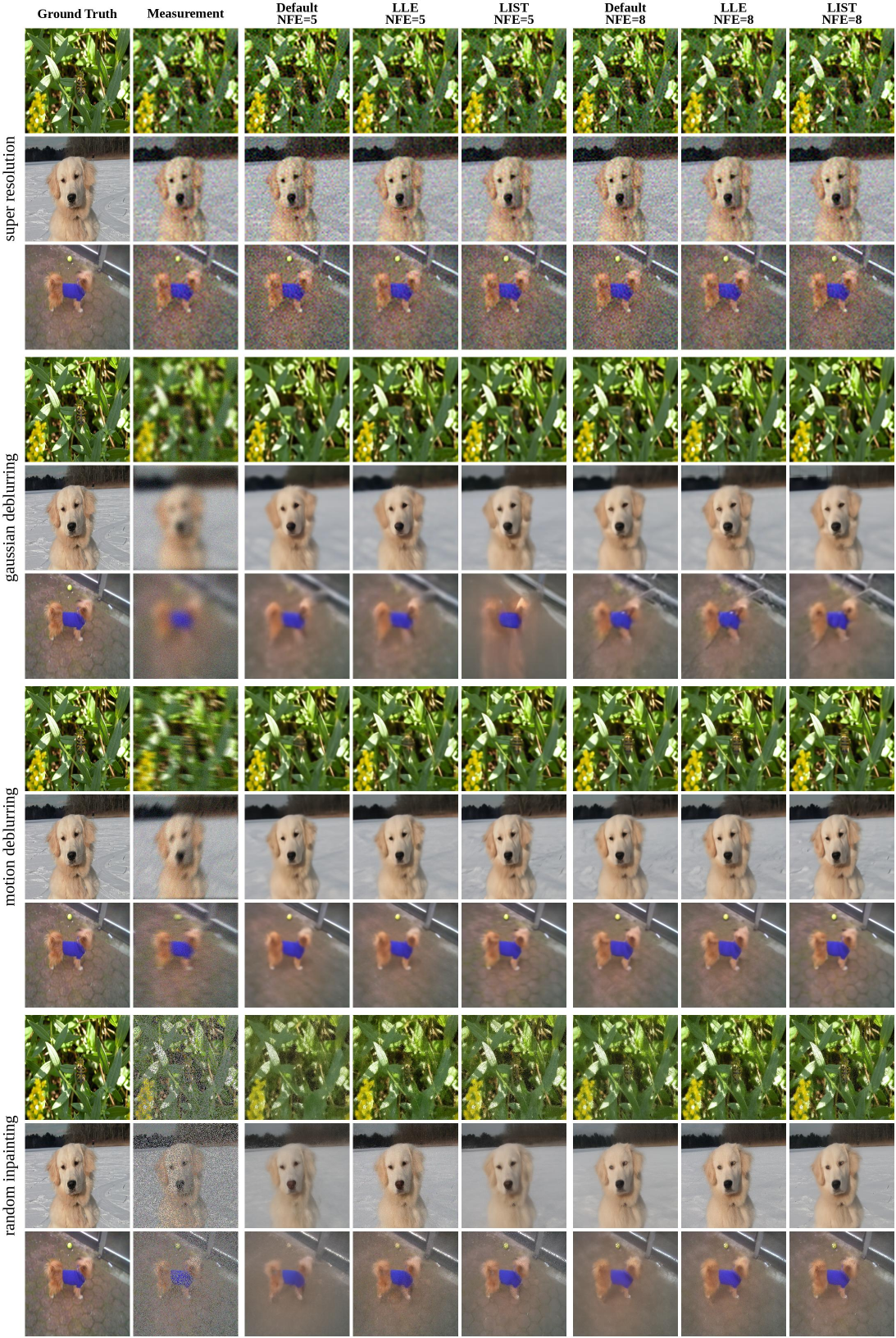}
    \caption{Qualitative comparisons on ImageNet with DDNM at 5 and 8 NFEs on the four inverse problems.}
    \label{fig:supp-qual-imagenet}
\end{figure*}

Figures~\ref{fig:supp-qual-ffhq} and~\ref{fig:supp-qual-imagenet} show qualitative comparisons for DDNM at 5 and 8 NFEs on the four inverse problems, complementing the motion deblurring examples of Figure~\ref{fig:qualitative}. As described in Appendix~\ref{sec:supp-evaluation}, all scheduling strategies use the same measurement and the same initial noisy state.

\clearpage
\bibliographystyle{IEEEtran}
\bibliography{reference}

\end{document}